\documentclass{ieeeaccess}
\usepackage[numbers,sort&compress]{natbib}
\usepackage{amsmath,amssymb,amsfonts}
\usepackage{amsthm}
\usepackage{mathtools}
\usepackage{graphicx}
\usepackage{booktabs}
\usepackage{array}
\usepackage{multirow}
\usepackage{url}
\usepackage[hidelinks]{hyperref}
\usepackage{bm}
\makeatletter
\AtBeginDocument{\DeclareMathVersion{bold}
\SetSymbolFont{operators}{bold}{T1}{times}{b}{n}
\SetSymbolFont{NewLetters}{bold}{T1}{times}{b}{it}
\SetMathAlphabet{\mathrm}{bold}{T1}{times}{b}{n}
\SetMathAlphabet{\mathit}{bold}{T1}{times}{b}{it}
\SetMathAlphabet{\mathbf}{bold}{T1}{times}{b}{n}
\SetMathAlphabet{\mathtt}{bold}{OT1}{pcr}{b}{n}
\SetSymbolFont{symbols}{bold}{OMS}{cmsy}{b}{n}
\renewcommand\boldmath{\@nomath\boldmath\mathversion{bold}}}
\makeatother

\theoremstyle{definition}
\newtheorem{theorem}{Theorem}
\newtheorem{proposition}[theorem]{Proposition}

\newtheorem{cor}[theorem]{Corollary}

\newtheorem{remark}[theorem]{Remark}
\newtheorem{assumption}{Assumption}

\newcommand{\E}{\mathbb{E}}
\newcommand{\Var}{\mathrm{Var}}

\newcommand{\sig}{\sigma}

\begin{document}

\history{Date of publication xxxx 00, 0000, date of current version xxxx 00, 0000.}
\doi{10.1109/ACCESS.2024.0429000}

\title{What Does a Fitted Temperature Measure?}

\author{\uppercase{Noriaki Abe}\authorrefmark{1}
and \uppercase{Gendo Kumoi}\authorrefmark{1}, \IEEEmembership{Member, IEEE}}
\address[1]{Nagaoka University of Technology, Nagaoka, Niigata 940-2188, Japan}

\tfootnote{This work was supported by JSPS KAKENHI Grant Number JP24K20833 and by the JSPS Program for Forming Japan's Peak Research Universities (J-PEAKS), Grant Number JPJS00420240017.}

\markboth
{Abe and Kumoi: What Does a Fitted Temperature Measure?}
{Abe and Kumoi: What Does a Fitted Temperature Measure?}

\corresp{Corresponding authors: Noriaki Abe (e-mail: s233304@stn.nagaokaut.ac.jp) and Gendo Kumoi (e-mail: kumoi@vos.nagaokaut.ac.jp).}

\begin{abstract}
Temperature scaling calibrates a classifier with a single scalar $T$ that minimizes the negative log-likelihood on a validation set.
Under an additive Gaussian noise model in logit space, $T$ is often read as the noise level.
We show that this interpretation fails, and we characterize what the fitted temperature $T_{\mathrm{eff}}$, the reciprocal of the Platt scaling slope, measures.
First, when the true logit has a finite variance, $T_{\mathrm{eff}}$ measures the product of smoothing by the noise and shrinkage toward the prior.
Second, if the classifier logit has the same scale as the true logit, the observable logit variance separates the two factors, and the logit-error variance can be estimated without knowing the true logit.
Third, once a scale mismatch is allowed, the logit-error variance is not point identified.
Under Gaussianity and the probit approximation, the identified set, given in closed form, implies only an upper bound $\alpha\le T_{\mathrm{eff}}$ on the scale coefficient $\alpha$ of the classifier logit and a lower bound on the logit-error variance; $\alpha=1$ can be refuted but not confirmed.
The routes to point identification either require unrealistically large samples or break down under assumption violations of the size observed in our semi-synthetic setting.
In a semi-synthetic setting where the true logit is known (CIFAR-10/100, 52,200 column-epoch observations), the upper bound holds in 99.9\% of the observations, and the estimator underestimates the logit-error variance in every observation with $\alpha\le0.95$.
Our contribution is the interpretation of the fitted temperature, not calibration performance.
\end{abstract}

\begin{keywords}
Calibration, errors-in-variables, identifiability, logit-noise model, measurement error, partial identification, Platt scaling, temperature scaling
\end{keywords}

\titlepgskip=-15pt

\maketitle

\section{Introduction}
\label{sec:intro}

Modern classifiers are accurate but often overconfident, and taking their predicted probabilities at face value
can lead to dangerous decisions \citep{pmlr-v70-guo17a}.
Temperature scaling, the most widely used correction, fits a single scalar $T$ that minimizes the negative log-likelihood (NLL) on a validation set
and replaces the logit with $\hat\theta/T$.
It is easy to implement and preserves the ranking of probabilities even in the multi-class case, and it has become the de facto standard.

The temperature is commonly explained by an additive noise model in logit space.
Let $\theta^*$ be the true logit and $\hat\theta=\theta^*+\varepsilon$ the logit output by the classifier,
with $\varepsilon\sim\mathcal N(0,\tau^2)$.
The probit approximation of \citet{MacKay1992Classification} to $\E[\sig(\theta^*)\mid\hat\theta]$ with a flat prior on $\theta^*$ then gives
$T=\sqrt{1+\pi\tau^2/8}$.
Under this relation, the temperature is interpreted as a reading of the noise level:
measuring $T$ reveals $\tau$.

In our previous work~\citep{abe2026logitnoise}, we formulated this logit-noise model within Bayesian decision theory
and derived the Bayes-optimal calibration function as a posterior mean under a Gaussian prior $\mathcal N(\mu,s^2)$ on the true logit.
We also showed that its probit approximation is the logistic function of an affine function of the logit (of Platt type),
and that it reduces to temperature scaling in the flat-prior limit ($s^2\to\infty$), where the above $T=\sqrt{1+\pi\tau^2/8}$
holds.
However, that work discusses the correspondence between the temperature and the noise only in the flat-prior limit,
and does not address what the fitted temperature measures under $s^2<\infty$.

We address this question and determine the conditions under which the interpretation of the temperature holds.
In real classification problems, the true logit has a finite variance.
The posterior mean is then subject not only to smoothing by the noise but also to shrinkage toward the prior,
and the fitted temperature measures the product of the two (Section~\ref{sec:prop}).
Reading $\tau$ off $T$ therefore gives a systematically biased estimate.

This conflation can be partly resolved. Using the fact that $\Var(\hat\theta)=s^2+\tau^2$ is observable,
$s^2$ and $\tau^2$ can be separated from the two equations for the temperature and the variance (Section~\ref{sec:cor}).
This separation, however, presupposes that the scale of the classifier logit matches that of the true logit ($\alpha=1$ in the model $\hat\theta=\alpha\theta^*+\delta+\varepsilon$ of Section~\ref{sec:ident}).
The central result of this paper is that this premise can be refuted but not confirmed from $(\hat\theta,y)$, and that it does break down in our semi-synthetic setting.

In Section~\ref{sec:ident}, we show by a constructive counterexample that once a scale mismatch is allowed, the logit-error variance is not point identified.
We then state precisely what can be inferred from the observables.
Under Gaussianity and the probit approximation, the observables imply only two things: the upper bound $\alpha\le T_{\mathrm{eff}}$ ($T_{\mathrm{eff}}$ is the reciprocal of the Platt slope; Section~\ref{sec:prop}) and a lower bound on the logit-error variance (partial identification).
Hence $T_{\mathrm{eff}}<1$ establishes a scale compression ($\alpha<1$), whereas $\alpha=1$ cannot be confirmed when $T_{\mathrm{eff}}\ge1$.
The information needed for point identification comes only from constraints on the functional form of the distributions
(the curvature of the link, the absence of an additive shift, and the shape of the distribution of $\theta^*$),
and we show quantitatively that every such constraint either requires unrealistically large samples to detect the signal it relies on or breaks down under assumption violations as large as those observed in our semi-synthetic setting.
The non-identification is not a flaw in the implementation of the estimator but a limit on the information contained in the observable quantities.
In Section~\ref{sec:mismatch}, we show that this mismatch does occur in our semi-synthetic setting and dominates the estimation error.
Since the estimator returns the point $\alpha=1$ of the identified set, it always underestimates when $\alpha<1$, whereas for $\alpha>1$ it overestimates only under an additional condition (Proposition~\ref{prop:bounds}).
On the semi-synthetic columns, this prediction holds almost perfectly on the $\alpha<1$ side and fails in the band where $\alpha$ slightly exceeds one.

\paragraph{Contributions.}
\begin{enumerate}
\item Decomposition of the fitted temperature (Proposition~\ref{prop:teff}, Corollary~\ref{cor:est}).
  The fitted temperature measures the product of noise and prior shrinkage, and the flat-prior relation $T=\sqrt{1+\pi\tau^2/8}$ is merely its limit as $s^2\to\infty$.
  Using $\Var(\hat\theta)$ in addition yields an estimator that separates the two.
\item Limits of identification under scale mismatch (Section~\ref{sec:ident}). Allowing a mismatch in the scale and location of the logit leaves five unknowns and four observables,
  and the logit-error variance is not point identified. We construct configurations whose calibration curves and $\Var(\hat\theta)$ coincide
  while their logit-error variances $\tau^2_{\mathrm{oracle}}$ differ by a factor of 4.5. We give in closed form the identified set obtained from the observables
  and show $\alpha\le T_{\mathrm{eff}}$ and a lower bound on the logit-error variance (Proposition~\ref{prop:bounds}).
  We show quantitatively that the three routes to point identification (curvature, location, and shape) all rely on untestable constraints on the functional form of the distributions,
  and that each either requires unrealistically large samples to detect the signal it relies on or breaks down under assumption violations as large as those observed in our semi-synthetic setting.
\item Empirical evidence that, in our semi-synthetic setting, scale mismatch dominates the estimation error (Section~\ref{sec:mismatch}).
  We measure $\alpha$ directly in a semi-synthetic setting where $\theta^*$ is known, and we show that the bounds of the identified set hold in 99.9\% of the observations even on columns where Gaussianity and the probit approximation fail,
  that the bias of the estimator has the predicted direction on the $\alpha<1$ side,
  and that the advantage of the estimator over the flat-prior formula is limited to situations with $\alpha\approx1$.
  We tested the last point as a pre-specified hypothesis with CNNs trained on raw images.
\end{enumerate}
The calibration map itself is not new (Remark~\ref{rem:platt});
our contribution is the interpretation of its parameters, not calibration performance.
The code, the saved results, and the Lean proofs are available at \url{https://github.com/TMLlaboratory/fitted-temperature}.

\section{Setting}
\label{sec:setup}

We consider the binary case. For an input $x$, we write the true log-odds as
$\theta^*(x)=\log\frac{p^*(x)}{1-p^*(x)}$
and the log-odds output by the classifier as $\hat\theta(x)$. The label follows
$y\mid x\sim\mathrm{Bernoulli}(\sig(\theta^*(x)))$,
where $\sig(\cdot)$ is the logistic function.

\begin{assumption}[Logit noise]
\label{as:noise}
$\hat\theta=\theta^*+\varepsilon$, where $\varepsilon\sim\mathcal N(0,\tau^2)$ is independent of $\theta^*$.
Moreover, $\theta^*\sim\mathcal N(\mu,s^2)$.
\end{assumption}

The limit $s^2\to\infty$ is the flat prior, and the correspondence with the temperature in our previous work~\citep{abe2026logitnoise}
is derived in this limit. We study the meaning of the temperature under $s^2<\infty$.
Assumption~\ref{as:noise} does not hold exactly on real data.
In Section~\ref{sec:real} we measure its violations and show the conditions under which the estimator still works,
and in Sections~\ref{sec:ident} and \ref{sec:mismatch} the conditions under which it stops working.

\paragraph{Estimand.}
The quantity we estimate is the variance of the error of the classifier logit,
\begin{equation}
\label{eq:estimand}
\tau^2_{\mathrm{oracle}}:=\Var(\hat\theta-\theta^*),
\end{equation}
which we call the logit-error variance (the subscript indicates that computing it requires $\theta^*$).
We write $\tau_{\mathrm{oracle}}=(\tau^2_{\mathrm{oracle}})^{1/2}$ for the corresponding standard deviation.
This quantity does not depend on how the model is decomposed, can be computed directly given $\theta^*$, and is what we use to score the semi-synthetic experiments.
Under Assumption~\ref{as:noise}, $\tau^2_{\mathrm{oracle}}=\tau^2$.
When the assumption fails and the scale of $\hat\theta$ departs from that of the true logit, the two no longer coincide (Section~\ref{sec:ident}),
and $\tau^2$ becomes a structural parameter that is defined only once such a decomposition is assumed.
Note also that $\tau^2_{\mathrm{oracle}}$ is a variance, not a mean squared error, and does not include the mean shift $\E[\hat\theta-\theta^*]$.
The mean shift is absorbed by the Platt intercept, and the estimator uses only scale information (Section~\ref{sec:cor}).

The Bayes-optimal calibration function is $\E[\sig(\theta^*)\mid\hat\theta]$ \citep{abe2026logitnoise}.
Under Assumption~\ref{as:noise}, $\theta^*\mid\hat\theta$ is Gaussian
with mean and variance
\begin{equation}
\label{eq:posterior}
m(\hat\theta)=\mu+A\,(\hat\theta-\mu),\qquad
v^2=\tau^2 A,\qquad
A=\frac{s^2}{s^2+\tau^2}.
\end{equation}
Here $A$ is the shrinkage factor, and $A\to1$ under the flat prior.

\paragraph{Relation to the multi-class temperature.}
In practice, temperature scaling fits a single scalar to the whole multi-class logit vector.
The unit of our analysis is the binary marginal of the multi-class problem, that is, each column of an error-correcting output code (ECOC) \citep{dietterich1995ecoc}, of which one-vs-rest is a special case, whose binary classifiers have been analyzed as noisy channels \citep{kumoi2026reliability},
and the fitted temperature (the reciprocal of the Platt slope, defined in Section~\ref{sec:prop}) is also obtained column by column.
Since each column splits the classes differently, $(s^2,\tau^2)$ and the fitted temperature can differ across columns.
Moreover, the true log-odds of a column is the logit of the sum of the posterior probabilities of the classes whose bit is one in that column, which is a nonlinear function of the per-class logits.
Combining per-column probabilities back into class probabilities is the decoding problem of ECOC; whether product decoding agrees with the MAP decision depends on the structure of the code \citep{kumoi2026product}.
Hence, in general, a single temperature applied to the whole multi-class logit vector does not correspond to the per-column fitted temperatures.
In our semi-synthetic setting (frozen features, \texttt{matched} condition, Section~\ref{sec:ident-exp}), the spread across the columns of the same model at the same epoch,
measured by the ratio of the 90th to the 10th percentile, was 1.2--1.5 for $s^2$, 1.2 for $\tau^2_{\mathrm{oracle}}$, and 1.1 for the fitted temperature.
Our propositions do not directly answer what a single multi-class temperature measures.
Whether the conflation of noise and prior shrinkage (Proposition~\ref{prop:teff}) and the non-identification under scale mismatch (Section~\ref{sec:ident})
arise in the same form for the multi-class temperature is outside the scope of this paper.
For example, in the real-label run of Appendix~\ref{app:epoch}, a single temperature fitted to the softmax output of a network trained on the same features
is below one only for the first two epochs and exceeds one at epoch 3,
whereas the median of the per-column fitted temperatures of the same run stays below one until epochs 11--13.
Therefore, a multi-class temperature above one does not guarantee that condition (S1) of Section~\ref{sec:scope}, $T_{\mathrm{eff}}>1$, holds column by column.

\section{The Fitted Temperature as a Product of Noise and Prior Shrinkage}
\label{sec:prop}

\begin{proposition}
\label{prop:teff}
Under Assumption~\ref{as:noise}, using the probit approximation
$\E[\sig(z)]\approx\sig\!\left(\bar z/\sqrt{1+\pi\Var(z)/8}\right)$ for a Gaussian $z$ with mean $\bar z$,
the Bayes-optimal calibration function is
\begin{equation}
\label{eq:bayesmap}
\E[\sig(\theta^*)\mid\hat\theta]\;\approx\;
\sig\!\left(\frac{\mu+A(\hat\theta-\mu)}{\sqrt{1+\pi\tau^2A/8}}\right).
\end{equation}
In particular, when $\mu=0$, this coincides with temperature scaling at $T_{\mathrm{eff}}$, $\sig(\hat\theta/T_{\mathrm{eff}})$, where
\begin{equation}
\label{eq:teff}
\boxed{\;\begin{aligned}T_{\mathrm{eff}}&=\frac{\sqrt{1+\pi v^2/8}}{A}
=\frac{\sqrt{1+\pi\tau^2A/8}}{A},\\ A&=\frac{s^2}{s^2+\tau^2}.\end{aligned}\;}
\end{equation}
As $s^2\to\infty$, $A\to1$ and $v^2\to\tau^2$, and
$T_{\mathrm{eff}}$ reduces to $\sqrt{1+\pi\tau^2/8}$.
\end{proposition}

\begin{proof}
Substitute \eqref{eq:posterior} into the probit approximation.
When $\mu=0$, the numerator is $A\hat\theta$, and
$\sig(A\hat\theta/\sqrt{1+\pi v^2/8})=\sig(\hat\theta/T_{\mathrm{eff}})$ gives \eqref{eq:teff}.
\end{proof}

Equation~\eqref{eq:bayesmap} itself is the same as the probit approximation under the Gaussian prior in our previous work~\citep{abe2026logitnoise}.
The point of Proposition~\ref{prop:teff} is to reread it as a temperature and to write
$T_{\mathrm{eff}}$ as a function of $(s^2,\tau^2)$ in \eqref{eq:teff}.
The noise variance $\tau^2$ enters $T_{\mathrm{eff}}$ in two places: the smoothing term in the numerator and the shrinkage factor $A$ in the denominator.
The temperature obtained by minimizing the validation NLL therefore measures the product of these two factors, not $\tau$ alone.
Since the NLL is a strictly proper scoring rule, the calibration map that minimizes the population NLL coincides with the Bayes-optimal calibration function whenever the fitted family contains it.
Under the probit approximation, \eqref{eq:bayesmap} lies in the Platt family $\sig(a\hat\theta+b)$, and its slope is
$a=A/\sqrt{1+\pi\tau^2A/8}=1/T_{\mathrm{eff}}$ regardless of $\mu$.
We therefore call the reciprocal $1/a$ of the slope fitted by Platt scaling the \emph{fitted temperature} and denote it by the same symbol $T_{\mathrm{eff}}$.
Under Assumption~\ref{as:noise}, the fitted temperature coincides with \eqref{eq:teff} up to the error of the probit approximation.
The temperature-only fit $T$ of temperature scaling, with the intercept fixed at zero, corresponds to the special case $\mu=0$, in which $T$ coincides with $1/a$.
The error of the probit approximation appears as the error floor of the estimator in Section~\ref{sec:synth}.
Inverting the flat-prior relation $T=\sqrt{1+\pi\tau^2/8}$ gives the \emph{flat-prior formula}
$\hat\tau^2_{\mathrm{flat}}=8(T^2-1)/\pi$, the baseline against which we compare.
We evaluate it at the fitted temperature $1/a$ on the synthetic data of Section~\ref{sec:synth}, where $\mu=0$ and $1/a$ nearly coincides with the temperature-only fit $T$,
and at $T$ itself on the semi-synthetic data of Sections~\ref{sec:real} and \ref{sec:mismatch}.
Reading the temperature through the flat-prior formula produces a systematic error whose size depends on $s^2/\tau^2$
(quantified in Section~\ref{sec:synth}).

\begin{remark}[The calibration map lies in the Platt scaling family]
\label{rem:platt}
When $\mu\neq0$, \eqref{eq:bayesmap} has an intercept and cannot be represented by the temperature-only fit.
Equation~\eqref{eq:bayesmap} passes an affine function of $\hat\theta$ through the logistic function,
and under the probit approximation it lies in the family of Platt scaling \citep{Platt1999}, $\sig(a\hat\theta+b)$
(this agreement in functional form is also pointed out in our previous work~\citep{abe2026logitnoise}).
Indeed, on synthetic data, the mean squared error (MSE) against $p^*$ of the calibrator assembled from the estimated $(s^2,\tau^2)$ via \eqref{eq:bayesmap}
differed from that of plain Platt scaling by 0.6\%.
When the prior mean is shifted, the temperature-only fit is insufficient and the Platt intercept is needed: on synthetic data with the prior mean set to $-2$, the median relative error of the estimate of $\tau^2$ (Section~\ref{sec:cor}) was 6.8 times larger with the temperature-only fit than with the Platt slope.
This is why we use the Platt slope for estimation in what follows.
Accordingly, we make no claim about calibration performance. What is new is not the calibration map but the interpretation of its parameters;
the question we answer is not ``how to calibrate'' but ``what the fitted temperature measures''.
\end{remark}

\section{An Observable Estimator of \texorpdfstring{$\tau^2$}{tau squared}}
\label{sec:cor}

Proposition~\ref{prop:teff} gives only one equation for the two unknowns $(s^2,\tau^2)$.
The other comes from the output of the classifier itself.

\begin{cor}
\label{cor:est}
Under Assumption~\ref{as:noise},
\begin{equation}
\label{eq:V}
V\;:=\;\Var(\hat\theta)\;=\;s^2+\tau^2
\end{equation}
can be measured without knowing $\theta^*$.
Equations~\eqref{eq:teff} and \eqref{eq:V} are two equations in the two unknowns $(s^2,\tau^2)$;
they have a unique solution when $T_{\mathrm{eff}}>1$ and no solution when $T_{\mathrm{eff}}\le1$.
\end{cor}

\begin{proof}
For fixed $V$, $s^2=V-\tau^2$ and $A=(V-\tau^2)/V$, and \eqref{eq:teff} can be written as
$T_{\mathrm{eff}}^2=1/A^2+\pi\tau^2/(8A)$. On $\tau^2\in(0,V)$, both terms on the right-hand side
increase in $\tau^2$, so $T_{\mathrm{eff}}$ is a continuous, strictly increasing function from $1$ ($\tau^2\to0$) to
$\infty$ ($\tau^2\to V$), and the claim follows.
The solution is found by bisection.
\end{proof}

We call the $\tau^2$-component of this solution, with $V$ and $T_{\mathrm{eff}}=1/a$ replaced by their estimates on the calibration set (see below), the estimator $\hat\tau^2$;
it is undefined when $T_{\mathrm{eff}}\le1$.
The absence of a solution for $T_{\mathrm{eff}}\le1$ is not an implementation artifact but a boundary of the generative model;
we treat this boundary as part of the scope of applicability in Section~\ref{sec:scope}.
In practice, as defined in Section~\ref{sec:prop}, we fit Platt scaling $\sig(a\hat\theta+b)$
and use $1/a$ as $T_{\mathrm{eff}}$ (Remark~\ref{rem:platt}).
The estimator uses only scale information, namely $V$ and the Platt slope, and discards the intercept.
Hence the estimate is exactly invariant to an additive shift in $\hat\theta$, since neither $V$ nor the maximum-likelihood Platt slope changes;
by contrast, a shift of $0.03$ biases the estimate of $\alpha$ obtained by the location route (L2) of Section~\ref{subsec:exact} by up to $0.19$.
Using the intercept as well might seem to add location information,
but that information depends on the untestable assumption that there is no additive shift (Section~\ref{subsec:exact}).

The only quantities required are the labels and the classifier logits; the true $\theta^*$ is not needed.
This distinguishes our estimator from oracle quantities that require $\theta^*$.

\subsection{Scope of Applicability}
\label{sec:scope}

The estimator is subject to three scope conditions, all of which we examine experimentally (Sections~\ref{sec:synth}--\ref{sec:mismatch}).

\paragraph{(S1) $T_{\mathrm{eff}}>1$.}
When $T_{\mathrm{eff}}\le1$, the equations of Corollary~\ref{cor:est} have no solution.
In the semi-synthetic experiments, we check this condition per epoch with a column-level proxy defined in Section~\ref{sec:real}.
The absence of a solution here is not a defect of the estimator: in this region, Proposition~\ref{prop:bounds} gives $\alpha\le T_{\mathrm{eff}}\le1$,
that is, $\alpha\le1$, and whenever $T_{\mathrm{eff}}<1$ the observables alone establish a scale compression ($\alpha<1$).
For an MLP trained on frozen features with real labels, 96.0\% of the column-epoch observations in the first ten epochs of training fell into this region (mean over three seeds; Appendix~\ref{app:epoch}).
In contrast, for ResNet-18 \citep{he2016deep} students trained on raw images, the column median of $T_{\mathrm{eff}}$ already exceeded one at epoch 1 ($1.09$--$1.20$), although 13--26\% of the columns were still below one; the small convolutional student stayed near one (Section~\ref{sec:cnn}).
Whether training enters this region depends on the training setup.

\paragraph{(S2) $s^2/\tau^2\lesssim30$.}
When the prior is extremely wide compared with the noise, the estimator becomes indistinguishable from the flat-prior formula.
In this region, both hit a floor (10--20\% in the population limit) due to the probit approximation (Section~\ref{sec:synth}).
The region where correction is actually needed is $s^2/\tau^2\lesssim30$, and there the estimator is clearly better.

\paragraph{(S3) Matching logit scale.}
The scale of the classifier logit must match that of the true logit
($\alpha=1$ in \eqref{eq:deficit} of Section~\ref{sec:ident}).
A coefficient $\alpha<1$ arises when the representation cannot fully express $\theta^*$, and also early in training even with a matched representation (Section~\ref{sec:matched-alpha}),
and $\alpha>1$ when a well-trained classifier stretches its logits.
(S1) does not guarantee (S3). When $T_{\mathrm{eff}}>1$, the observables are consistent with both $\alpha=1$ and $\alpha\neq1$.
This is the most restrictive of the three conditions, and we treat it in Sections~\ref{sec:ident} and \ref{sec:mismatch}.

\section{Verification on Synthetic Data}
\label{sec:synth}

In this section, we determine the range over which the estimator beats the flat-prior formula on data where Assumption~\ref{as:noise} holds exactly.
We report the relative error $|\hat\tau^2-\tau^2_{\mathrm{oracle}}|/\tau^2_{\mathrm{oracle}}$ of an estimate $\hat\tau^2$ throughout;
on the synthetic data, which satisfy Assumption~\ref{as:noise}, we score against the generating value $\tau^2$.
We fix $\tau=0.7$ and sweep the width $s^2$ of the Gaussian prior.
We use $N=200{,}000$ samples per configuration, which is large enough for sampling noise to be negligible,
and five seeds, which capture variation across independent realizations of the generating process rather than uncertainty due to sample size.

\begin{table*}[t]
\caption{Relative error of $\tau^2$ against the prior-to-noise ratio (mean over 5 seeds). The top two rows are population-limit values without label noise, fitted with the true probability $p^*$ as a soft target. The bottom two rows are fitted with sampled labels. Bold marks the smaller of the two errors in each column, separately for the two blocks.}
\label{tab:scope}
\begin{center}
\begin{tabular}{lrrrrrr}
\toprule
$s^2/\tau^2$ & 0.5 & 2.0 & 8.2 & 32.7 & 130.6 & 522.4 \\
\midrule
Flat-prior formula (population limit) & 42.8 & 6.98 & 1.43 & 0.205 & \textbf{0.101} & \textbf{0.180} \\
Our estimator (population limit) & \textbf{0.002} & \textbf{0.010} & \textbf{0.016} & \textbf{0.107} & 0.172 & 0.197 \\
\midrule
Flat-prior formula (labels) & 42.6 & 6.95 & 1.43 & 0.206 & \textbf{0.091} & \textbf{0.260} \\
Our estimator (labels) & \textbf{0.010} & \textbf{0.013} & \textbf{0.036} & \textbf{0.106} & 0.160 & 0.276 \\
\bottomrule
\end{tabular}
\end{center}
\end{table*}

\begin{figure}[t]
\begin{center}
\includegraphics[width=\columnwidth]{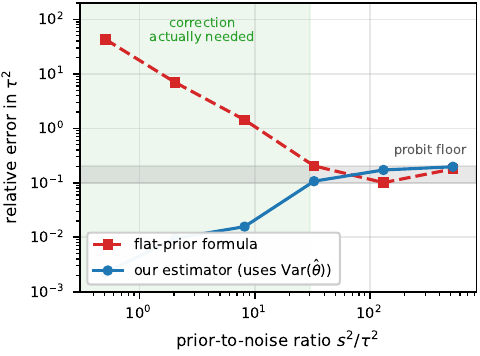}
\end{center}
\caption{Operating range of the estimator (same data as Table~\ref{tab:scope}).
In the region where correction is actually needed (green, $s^2/\tau^2\lesssim30$), our estimator is
more accurate than the flat-prior formula, by 1--4 orders of magnitude for $s^2/\tau^2\lesssim10$. As the prior widens, the two converge
and hit the floor due to the probit approximation (gray).}
\label{fig:scope}
\end{figure}

Table~\ref{tab:scope} and Fig.~\ref{fig:scope} justify the threshold in (S2).
For $s^2/\tau^2\lesssim10$ the estimator is 1--4 orders of magnitude more accurate than the flat-prior formula (about twice as accurate even at $s^2/\tau^2\approx30$),
and for $s^2/\tau^2\gtrsim50$ the two converge and hit a floor of 10--20\% in the population limit (9--28\% when fitted with labels).
The crossover is at $s^2/\tau^2\approx30$--$50$.
The median relative error of the estimator over the six points of Table~\ref{tab:scope} is $6.1\%$ in the population limit and $7.1\%$ when fitted with labels.
We also ran a separate sweep ($N=20{,}000$, $\tau\in\{0.3,0.7,1.5\}$) over five prior shapes (Gaussian, shifted Gaussian, uniform, Laplace, and bimodal).
In the region where prior and noise are comparable ($s^2/\tau^2\in[0.5,10]$), the mean relative error for the Gaussian prior was $0.074$,
and the median over the five shapes was $0.088$.
The error grows when the prior is not Gaussian (medians $0.21$ for the uniform and $0.18$ for the Laplace prior),
but stays below that of the flat-prior formula in the same sweep for every shape (medians $0.38$--$5.7$).

Giving soft targets instead of labels does not remove the floor (the error stays at $0.1$--$0.2$ for $s^2/\tau^2\gtrsim30$; Table~\ref{tab:scope}),
so it is not due to label sampling noise;
it is consistent with the structural error of the probit approximation.

\section{Verification on Real Image Features}
\label{sec:real}

Real data have no $\theta^*$, so the estimator cannot be scored on them.
We therefore use a semi-synthetic construction: we train a teacher on real labels, soften its logits with a teacher temperature
to obtain a known $p^*$, resample labels from it, and train a student on them.
The features and both networks are real; only the label-generating distribution is constructed.

We use CIFAR-100 \citep{krizhevsky2009learning}, frozen ResNet-50 \citep{he2016deep} features (PCA to 256 dimensions), an MLP, and the 31 columns of the BCH(31,11) code \citep{hocquenghem1959codes,bose1960class}
(each column of the code matrix splits the classes into two groups and thus defines one binary problem, which we also call a column).
The data splits and training settings are given in Appendix~\ref{app:details}.
The teacher's test accuracy is $0.700$--$0.706$.
A pre-specified validity condition selected a teacher temperature of $2$ ($1.5$ for one of the five model pairs described below):
the smallest temperature on the grid $\{1,1.5,2,3,4\}$ such that, on the calibration set, the median of the largest class probability of $p^*$ is in $0.30$--$0.85$,
at most 5\% of the examples have a largest class probability above $0.99$, and the most probable class under $p^*$ agrees with the teacher's prediction for at least 99\% of the examples.

We train five independent teacher--student pairs (model pairs), one per seed, and treat the model pair as the unit of aggregation.

\paragraph{Results.}
We say that an epoch satisfies (S1) when the temperature-only fit $T$ exceeds one on at least 95\% of the columns;
this is a column-level proxy for (S1) of Section~\ref{sec:scope}, and (S3), which requires $\alpha=1$, is not checked.
For the epochs satisfying (S1), we take the median relative error within each model pair; the median over the five model pairs is $0.125$ (range $0.103$--$0.135$),
compared with $1.273$ for the flat-prior formula under the same aggregation.
The estimator beats the flat-prior formula in all five pairs, with a median error ratio of 9.8
(with $n=5$, the smallest attainable two-sided $p$-value of the Wilcoxon signed-rank test is $0.0625$,
so we report agreement across all five pairs rather than significance).
Although the aggregation unit differs from that of the $6.1\%$ on synthetic data (the median over the $s^2$ sweep), the errors are of the same order.
Using the mean of the per-pair medians instead gives $0.120$ and $1.131$, respectively.
The estimator always uses the Platt slope $1/a$. The temperature-only fit $T$, with the intercept fixed at zero, is used only for the (S1) check (in this section and in Section~\ref{sec:mismatch}) and in the flat-prior formula (Section~\ref{sec:prop}).
On the semi-synthetic columns, the median ratio of $T$ to $1/a$ is $1.00$, and the decision ``above one or not'' agrees in 92--97\% of the column-epoch observations.

\paragraph{Choice of evaluation epochs.}
Before the experiment, we had fixed a rule that chooses the evaluation epoch from $T_{\mathrm{eff}}$ alone, without looking at the error of the estimator.
Evaluated under that rule (the first epoch satisfying (S1)),
the relative error of the estimator is $0.657$ against $0.454$ for the flat-prior formula, and the flat-prior formula wins in all five pairs.
At the first such epoch, $T_{\mathrm{eff}}$ of the columns has only just exceeded one,
so the rule selected epochs at the edge of (S1), where the solution $\hat\tau^2$ of Corollary~\ref{cor:est} tends to zero as $T_{\mathrm{eff}}\to1$.
The aggregate reported under Results (all epochs satisfying (S1)) was added in response to this diagnosis, that is, after we had seen the results.

\paragraph{Residual diagnostics.}
Diagnosing the residual $\hat\theta-\theta^*$ in a separate 3-seed run with the same construction (Appendix~\ref{app:epoch}) shows that Assumption~\ref{as:noise} is clearly violated
(Table~\ref{tab:resid}).

\begin{table*}[t]
\caption{Residual diagnostics (CIFAR-100; per-column medians averaged over 3 seeds). Under Assumption~\ref{as:noise}, the mean and excess kurtosis would be 0,
the slope 0, and the variance ratio 1. The variance ratio is the residual variance on the examples whose $|\theta^*|$ is in the top quartile divided by that on the examples whose $|\theta^*|$ is in the bottom quartile.}
\label{tab:resid}
\begin{center}
\begin{tabular}{lrrrrr}
\toprule
Epoch & 1 & 5 & 10 & 20 & 40 \\
\midrule
Mean & $+0.040$ & $+0.031$ & $+0.013$ & $+0.023$ & $-0.031$ \\
Excess kurtosis & $+2.22$ & $+1.96$ & $+1.64$ & $+2.80$ & $+3.73$ \\
Slope on $\theta^*$ & $-0.535$ & $-0.237$ & $-0.115$ & $+0.030$ & $+0.210$ \\
Variance ratio (tails/center) & 22.46 & 7.90 & 4.63 & 4.28 & 5.46 \\
\bottomrule
\end{tabular}
\end{center}
\end{table*}

The tails are heavy (excess kurtosis $+1.6$ to $+3.7$), the heteroscedasticity is strong (variance ratio 4.3--22.5),
and the slope of the conditional mean changes sign during training.
This slope corresponds to $\alpha-1$ in \eqref{eq:deficit},
and shows that $\alpha$ moves from below one to above one as training proceeds (Section~\ref{sec:matched-alpha}).
Even so, on CIFAR-100 the estimator recovers the logit-error variance with a median relative error of 12.5\% (the aggregate above).
In this setting, heavy tails and heteroscedasticity did not prevent the estimator from recovering $\tau^2_{\mathrm{oracle}}$, as long as $\alpha$ stayed close to one.

This result, however, depends on the scale of the classifier logit being close to that of the true logit under the conditions of this section
($\alpha=1.09$, Section~\ref{sec:matched-alpha}).
The next section examines theoretically what happens when this premise fails, and Section~\ref{sec:mismatch} shows that $\alpha$ departs substantially from one when the conditions are changed.

\section{Limits of Identification}
\label{sec:ident}

This section addresses (S3) of Section~\ref{sec:scope}. In short,
When the scale of the classifier logit departs from that of the true logit, the logit-error variance is not point identified.
Under Gaussianity and the probit approximation ((R1)--(R3) in Section~\ref{subsec:bounds}), all that can be inferred from the observables is
an upper bound $\alpha\le T_{\mathrm{eff}}$ on the scale coefficient and a lower bound on the logit-error variance (partial identification).
The information needed for point identification comes only from constraints on the functional form of the distributions (or, across columns, on the covariance structure), and none of these constraints can be tested from data.
Each constraint opens one route to identification, but every route either requires unrealistically large samples to detect the signal it relies on
or breaks down under assumption violations as large as those observed in our semi-synthetic setting.

\subsection{Counting}
\label{subsec:enum}

Under Assumption~\ref{as:noise}, the marginal distribution of $\hat\theta$ is Gaussian, and under the probit approximation the calibration curve $P(y=1\mid\hat\theta)$ takes the form
$\sig(a\hat\theta+b)$. The information observable from $(\hat\theta,y)$ therefore consists of exactly four quantities:
the mean $\bar m:=\E[\hat\theta]$ and variance $V$ of $\hat\theta$ (where $\bar m$ is not to be confused with the posterior mean $m(\cdot)$ of \eqref{eq:posterior}), and the Platt slope $a$ and intercept $b$.
The model of Assumption~\ref{as:noise} has three unknowns $(\mu,s^2,\tau^2)$,
and Corollary~\ref{cor:est} determines $(s^2,\tau^2)$ from two of the equations, those for $V$ and the slope.

When the scale of the classifier logit does not match that of the true logit, we write the output as
\begin{equation}
\label{eq:deficit}
\hat\theta=\alpha\,\theta^*+\delta+\varepsilon,
\end{equation}
where $\alpha=\mathrm{Cov}(\hat\theta,\theta^*)/s^2$ is the least-squares coefficient of $\hat\theta$ on $\theta^*$,
$\delta$ is an additive shift, and $\varepsilon$ is the remainder, uncorrelated with $\theta^*$.
The case $\alpha<1$ corresponds to a classifier whose representation cannot fully express $\theta^*$ (an insufficient representation) or that is early in training,
and $\alpha>1$ to a classifier that stretches its logits beyond the true ones.
The latter occurs as training proceeds even for a classifier with a sufficient representation (Section~\ref{sec:matched-alpha}).

There are now five unknowns $(\mu,s^2,\alpha,\tau^2,\delta)$, but the observables remain the same four.
If $\theta^*$ and $\varepsilon$ are Gaussian, the marginal distribution of $\hat\theta$ is $\mathcal N(\alpha\mu+\delta,\ \alpha^2s^2+\tau^2)$,
and under the probit approximation the calibration curve keeps the form $\sig(a\hat\theta+b)$, so a one-dimensional family of observationally equivalent parameter values remains regardless of the value of $\mu$.
The remaining degree of freedom is a direction along which the width of the prior and the scale mismatch move together without changing the observables (the smaller $\alpha$, the larger both $s^2$ and $\tau^2$; Table~\ref{tab:ident}).
Fixing $\mu=0$ and $\delta=0$ leaves three unknowns $(s^2,\alpha,\tau^2)$ and two observation equations $(V,a)$,
so the same structure appears in a simpler form. The construction below is carried out on this slice.

The logit-error variance~\eqref{eq:estimand} used for scoring splits as
\begin{equation}
\label{eq:oracle}
\tau^2_{\mathrm{oracle}}=\Var(\hat\theta-\theta^*)=(1-\alpha)^2s^2+\tau^2,
\end{equation}
and this decomposition also holds for $\alpha>1$. The first term varies along the unidentified direction.

\subsection{Counterexample by Construction}
\label{subsec:construct}

\begin{figure*}[t]
\begin{center}
\includegraphics[width=\linewidth]{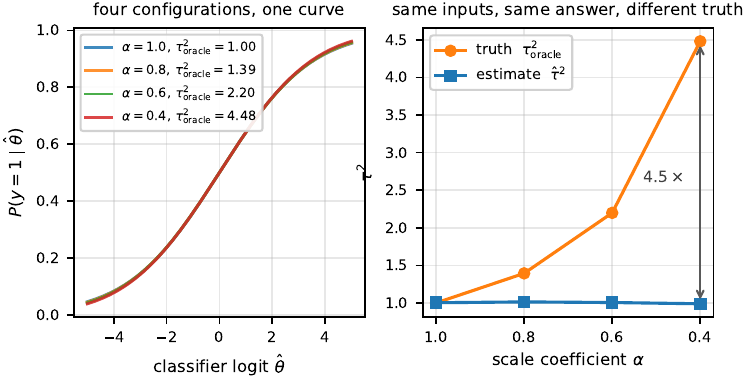}
\end{center}
\caption{Non-identification. Left: the calibration curves $P(y=1\mid\hat\theta)$ of the four configurations
(together with $\Var(\hat\theta)$) are indistinguishable.
Right: nevertheless, the scored ground truth $\tau^2_{\mathrm{oracle}}$ moves by a factor of 4.5,
while the estimator returns the same number.}
\label{fig:ident}
\end{figure*}

We solved for the family of $(\alpha,s^2,\tau^2)$ that gives the same $V$ and the same calibration slope,
generated data from each configuration, and ran the actual estimator
(Table~\ref{tab:ident}, Fig.~\ref{fig:ident}).

\begin{table*}[t]
\caption{Configurations with matching observables and different ground truths ($\mu=0$, $\delta=0$). The estimator returns the same number, while the scored ground truth moves by a factor of 4.5.}
\label{tab:ident}
\begin{center}
\begin{tabular}{rrrrrrr}
\toprule
$\alpha$ & $s^2$ & $\tau^2$ & $\Var(\hat\theta)$ & Platt slope & $\hat\tau^2$ & $\tau^2_{\mathrm{oracle}}$ \\
\midrule
1.0 & 2.000 & 1.000 & 2.997 & 0.5921 & \textbf{1.004} & \textbf{1.001} \\
0.8 & 2.681 & 1.284 & 3.001 & 0.5888 & \textbf{1.015} & \textbf{1.394} \\
0.6 & 4.000 & 1.560 & 3.000 & 0.5914 & \textbf{1.006} & \textbf{2.199} \\
0.4 & 7.393 & 1.817 & 2.996 & 0.5966 & \textbf{0.990} & \textbf{4.481} \\
\bottomrule
\end{tabular}
\end{center}
\end{table*}

The observables agree ($V$ within a factor of 1.0016 and the calibration slope within 1.0131),
the estimator returns the same number (within a factor of 1.025), and the scored ground truth moves by a factor of 4.48.
Because the estimator is computed from only the two observables matched across the four configurations, $V$ and the calibration slope,
it returns the same value regardless of how $\tau^2_{\mathrm{oracle}}$ is split between $\tau^2$ and $(1-\alpha)^2s^2$
(for example, at $\alpha=0.4$ the scale-mismatch term $(1-\alpha)^2s^2=2.66$ accounts for 59\% of $\tau^2_{\mathrm{oracle}}$).
Of the increase of $3.48$ in the ground truth, the change in the structural parameter $\tau^2$ itself ($1.00\to1.82$) contributes $0.82$, and the remaining $2.66$ comes from the scale-mismatch term.
At the level of the two quantities measured in practice, the calibration curve and $V$,
these configurations are indistinguishable.
Table~\ref{tab:ident} is the slice $\mu=0$, but for $\mu\neq0$ too, choosing $(\mu,\delta)$ for each configuration
makes all four observables $(\bar m,V,a,b)$ agree exactly.
For example, if we take $\mu=1$ for the configuration with $\alpha=1$, the observables of the four configurations coincide when $(\mu,\delta)=(1,0),\,(1.07,0.14),\,(1.20,0.28),\,(1.48,0.41)$, respectively, and for each configuration the required $\delta$ scales in proportion to $\mu$.

\begin{remark}[Correspondence with a classical identification problem]
\label{rem:eiv}
Equation~\eqref{eq:deficit} is an errors-in-variables model
in which the true regressor $\theta^*$ is observed only with error.
\citet{Reiersol1950} showed that in this linear model the coefficient is not identified
if and only if (a) the regressor is normally distributed and (b) the error has a normal component.
The model obtained by adding Gaussianity of $\theta^*$ and $\varepsilon$ to \eqref{eq:deficit} satisfies both (a) and (b).
That is, the non-identification in this section is not a new phenomenon:
placing a Gaussian logit-noise model in the calibration context produces a structure analogous to this classical non-identification.
The theorem can also be read in reverse: if the regressor is not normal, the coefficient is identified.
This is the third route of Section~\ref{subsec:exact}.
Note, however, that Reiers{\o}l's theorem concerns a linear model with a continuous outcome,
and its premises differ from those of our setting, where the outcome is Bernoulli and the link is known. We therefore regard Reiers{\o}l's setting as analogous to ours rather than equivalent.
\end{remark}

\subsection{Bounds from the Observables}
\label{subsec:bounds}

That the parameters are not point identified does not mean that nothing can be said from the observables.
In what follows, we assume (R1) $\theta^*$ is Gaussian, (R2) $\varepsilon$ is Gaussian and independent of $\theta^*$, and (R3) the probit approximation.
By the definition in \eqref{eq:deficit}, $\varepsilon$ is uncorrelated with $\theta^*$, but for the posterior to be Gaussian we need independence (joint Gaussianity of $(\theta^*,\varepsilon)$).
We write the slope of the posterior mean $\E[\theta^*\mid\hat\theta]$ as $\beta=\mathrm{Cov}(\theta^*,\hat\theta)/V=\alpha s^2/V$
(the slope of the reverse regression of $\theta^*$ on $\hat\theta$) and the posterior variance as $v^2=s^2\tau^2/V$.
We also assume $a>0$ (hence $\beta>0$ and $\alpha>0$).
The quantities $V$ and $a$ below are population quantities; in the experiments we substitute their estimates on the calibration set.

\begin{proposition}[Identified set]
\label{prop:bounds}
Under \eqref{eq:deficit} and (R1)--(R3), the set of $(\alpha,s^2,\tau^2)$ consistent with the observables $(V,a)$ is
the single curve parametrized by $v^2\ge0$,
\begin{equation}
\label{eq:idset}
\begin{aligned}
&\beta=a\sqrt{1+\pi v^2/8},\quad s^2=v^2+\beta^2V,\\
&\alpha=\frac{\beta V}{v^2+\beta^2V},\quad \tau^2=\frac{Vv^2}{v^2+\beta^2V}.
\end{aligned}
\end{equation}
On this curve, the following hold.
\begin{enumerate}
\item[(i)] $\alpha$ is strictly decreasing in $v^2$, and $\alpha\in(0,\,1/a]=(0,\,T_{\mathrm{eff}}]$. The upper end is attained at the endpoint $v^2=0$, where $\tau^2=0$.
\item[(ii)] $\tau^2_{\mathrm{oracle}}=V(1-\beta)^2+v^2$ is convex in $v^2$ and has a lower bound $L(V,a)=\min_{v^2\ge0}\{V(1-\beta)^2+v^2\}$ but no upper bound.
  $L=V(1-a)^2$ if and only if $\pi Va(1-a)/8\le1$.
\item[(iii)] The estimator $\hat\tau^2$ of Corollary~\ref{cor:est} equals $\tau^2_{\mathrm{oracle}}$ at the point $\alpha=1$ of this curve.
  The point $\alpha=1$ lies on the curve if and only if $T_{\mathrm{eff}}\ge1$.
\item[(iv)] When $T_{\mathrm{eff}}>1$, $\alpha<1$ always gives $\hat\tau^2<\tau^2_{\mathrm{oracle}}$ (underestimation).
  If $\pi Va(1-a)/8\le1$, every $\alpha>1$ gives $\hat\tau^2>\tau^2_{\mathrm{oracle}}$ (overestimation).
  If this condition fails, $\alpha>1$ can also give underestimation (overestimation holds when $\alpha$ is sufficiently close to one).
\end{enumerate}
\end{proposition}

\begin{proof}
Under (R1) and (R2), $\theta^*\mid\hat\theta$ is Gaussian with mean slope $\beta$ and variance
$v^2=s^2-\alpha^2s^4/V=s^2-\beta^2V$. By (R3), the Platt slope is $a=\beta/\sqrt{1+\pi v^2/8}$;
solving this for $\beta$ and substituting into $s^2=v^2+\beta^2V$, $\alpha=\beta V/s^2$, and $\tau^2=V-\alpha^2s^2$ gives \eqref{eq:idset}.
Conversely, every point on the curve is consistent with the observables: the Platt slope equals $a$ by construction,
and $\alpha^2s^2+\tau^2=V(\beta^2V+v^2)/s^2=V$.
(i) $1/\alpha=\beta+v^2/(\beta V)$, where $\beta$ increases in $v^2$
and the derivative of $v^2/\beta$ with respect to $v^2$ is $a^2(2+\pi v^2/8)/(2\beta^3)>0$, so $1/\alpha$ is strictly increasing.
At $v^2=0$, $\alpha=1/a$, and as $v^2\to\infty$, $\alpha\to0$.
(ii) Write $\tau^2_{\mathrm{oracle}}=(1-\alpha)^2s^2+\tau^2=s^2-2\alpha s^2+V=V(1-\beta)^2+v^2$ as $f(v^2)$,
and let $k(u)=\sqrt{1+\pi u/8}$ (so that $\beta=a\,k(v^2)$).
Substituting $k(u)-k(w)=(\pi/8)(u-w)/\{k(u)+k(w)\}$, for any $u,w\ge0$ we have
\begin{equation}
\label{eq:fdiff}
\begin{aligned}
f(u)-f(w)&=(u-w)\,h(u,w),\\
h(u,w)&=1+\frac{\pi Va^2}{8}-\frac{\pi Va/4}{k(u)+k(w)},
\end{aligned}
\end{equation}
where $h$ is strictly increasing in each argument.
Since the difference quotient $h(u,w)$ is increasing in each argument, $f$ is convex, and since $f(v^2)\ge v^2$, it has no upper bound.
$f$ is continuous and diverges as $v^2\to\infty$, so it attains a minimum $L$.
The minimum is at the endpoint $v^2=0$ if and only if $h(u,0)\ge0$ for all $u>0$.
Since $h(u,0)$ is increasing in $u$ and tends to $h(0,0)=1-\pi Va(1-a)/8$ as $u\to0$, this condition is equivalent to $\pi Va(1-a)/8\le1$.
(iii) Imposing $\alpha=1$ reduces \eqref{eq:deficit} to Assumption~\ref{as:noise}, and the equations become the two equations of Corollary~\ref{cor:est}.
By (i), the range of $\alpha$ is $(0,1/a]$, so $\alpha=1$ lies on the curve if and only if $1\le1/a$.
(iv) Let $u_1$ be the point with $\alpha=1$. There $\beta=A=s^2/V$, $v^2=\tau^2A$, and $a=A/k(u_1)$, and using $V(1-A)=\tau^2$ we obtain
$h(u_1,u_1)=1/k(u_1)^2=1/(1+\pi\tau^2A/8)>0$.
By (i), $\alpha<1$ corresponds to $u>u_1$, and since $h(u,u_1)>h(u_1,u_1)>0$, \eqref{eq:fdiff} gives $f(u)>f(u_1)=\hat\tau^2$ (underestimation).
$\alpha>1$ corresponds to $w<u_1$. If $\pi Va(1-a)/8\le1$, then $h(u_1,w)>h(0,0)\ge0$, so $f(w)<f(u_1)$ (overestimation).
Regardless of the condition, by continuity of $h$, $h(u_1,w)>0$ when $w$ is sufficiently close to $u_1$, which gives overestimation.
When the condition fails, there can be $\alpha>1$ without overestimation. For example, with $V=50$ and $a=1/2$ ($\pi Va(1-a)/8\approx4.9$),
at the endpoint $w=0$ of the curve ($\alpha=T_{\mathrm{eff}}=2$) we have $f(0)=12.5>f(u_1)\approx6.06$, which is underestimation.
\end{proof}

The algebraic and analytic parts of Proposition~\ref{prop:teff}, Corollary~\ref{cor:est}, and Proposition~\ref{prop:bounds}
(taking the formula for the Gaussian posterior and the probit approximation as premises) were verified mechanically in Lean~4 \citep{demoura2021lean4} with Mathlib \citep{mathlib2020} (in the repository given in Section~\ref{sec:intro}).
For the observables of Table~\ref{tab:ident} ($V=3$, $a=0.592$), we also numerically checked the value of the quantity in condition (ii), $\pi Va(1-a)/8\approx0.28$,
the upper bound $1/a\approx1.69$, and the lower bound $L=V(1-a)^2\approx0.50$.

The case $T_{\mathrm{eff}}=1$ in Proposition~\ref{prop:bounds} (iii) is the one where the point $\alpha=1$ degenerates to the endpoint $v^2=0$ ($\tau^2=0$) of the curve.
Corollary~\ref{cor:est} excludes this case and assumes $T_{\mathrm{eff}}>1$.

The bound $\alpha\le1/\beta$, which underlies (i), is one side of the classical Gini--Frisch bounds of measurement-error theory
\citep{gini1921,frisch1934} in which the reciprocal of the reverse-regression slope bounds the true coefficient from above.
In essence, it is the Cauchy--Schwarz inequality $\alpha\beta=\mathrm{Corr}(\theta^*,\hat\theta)^2\le1$ \citep{hausman2001},
which requires no distributional assumption.
The slope $\beta$ is not observable, but under (R3) the Platt slope $a$ is $\beta$ shrunk by the posterior uncertainty.
This has the same structure as the classical result that passing a covariate with normal error through a probit attenuates the coefficient
\citep{carroll2006measurement}.
Combining the two, the classical reverse-regression bound appears in calibration as the fitted temperature itself, $\alpha\le T_{\mathrm{eff}}$.
In the language of econometrics, the non-identification in this section is a failure of point identification, and the identified set is neither empty nor the whole parameter space;
this is partial identification \citep{tamer2010partial}.

Two consequences follow from Proposition~\ref{prop:bounds}.
First, $\alpha=1$ can be refuted but not confirmed from the observables.
If $T_{\mathrm{eff}}<1$, then $\alpha<1$ is established, and, apart from the boundary $T_{\mathrm{eff}}=1$, the region where (S1) fails is exactly the region in which the observables establish scale compression.
When $T_{\mathrm{eff}}\ge1$, the observables are the same for $\alpha=1$, for any smaller $\alpha$, and for any stretching with $1<\alpha\le T_{\mathrm{eff}}$.
Second, when $T_{\mathrm{eff}}>1$, where the estimator is defined, (iv) implies that the estimator always underestimates when $\alpha<1$.
Overestimation is conditional, and the estimator can underestimate even when $\alpha>1$.
The four configurations of Table~\ref{tab:ident} are points on this curve, and the smaller $\alpha$ is, the larger $\tau^2_{\mathrm{oracle}}$ is.

\paragraph{Check on the semi-synthetic columns.}
The proposition holds under (R1)--(R3), but on semi-synthetic columns where these assumptions fail, the bounds still hold in almost all observations.
In the semi-synthetic setting of Section~\ref{sec:mismatch} (24,600 frozen-feature and 27,600 raw-image CNN observations, 52,200 column-epoch observations in total),
measuring $\alpha$ directly from $\theta^*$ shows that $\alpha\le T_{\mathrm{eff}}$ holds in 99.9\% of the observations.
For the temperature-only fit $T$ with the intercept fixed at zero, $\alpha\le T$ also holds in 99.3\% (frozen features) and 100\% (CNN) of the observations.
Since the columns and epochs of the same model pair are not independent samples, these proportions are descriptive summaries.
As a gauge of uncertainty, a bootstrap that resamples model pairs (25 frozen-feature pairs and 30 CNN pairs; 2,000 replicates)
gives a 95\% interval of $[99.8\%,\,99.99\%]$ for the 99.9\%, and violations occur in 5 of the 55 pairs.
All 39 violations are in the frozen-feature CIFAR-10 \texttt{matched} condition (1.3\% of its observations), with a median relative excess of $\alpha$ over $T_{\mathrm{eff}}$ of 1\%.
Of the 11,257 observations with $T_{\mathrm{eff}}<1$, all have $\alpha<1$ except one violation of $\alpha\le T_{\mathrm{eff}}$ (frozen features, $\alpha=1.008$, $T_{\mathrm{eff}}=0.994$).
The lower bound $\tau^2_{\mathrm{oracle}}\ge L(V,a)$ also holds in every observation, but the lower bound is loose
(the median of $L/\tau^2_{\mathrm{oracle}}$ is $0.11$ for frozen features and $0.01$ for CNN).
The intermediate inequality $a\le\beta$, by contrast, holds in only 81\% (frozen features) and 96\% (CNN) of the observations with $T_{\mathrm{eff}}>1$, where the estimator is defined.
The upper bound survives because the inequality $\alpha\beta\le1$ holds with slack.

\subsection{Identification by Functional Form and Its Fragility}
\label{subsec:exact}

The non-identification of Section~\ref{subsec:enum} relies on all three of (R1) $\theta^*$ is Gaussian, (R2) $\varepsilon$ is Gaussian and independent of $\theta^*$,
and (R3) the probit approximation.
Dropping (R1) or (R3), or imposing $\delta=0$, introduces information that identifies $\alpha$.
By analogy with Remark~\ref{rem:eiv}, dropping (R2) alone would identify $\alpha$ only if $\varepsilon$ had no Gaussian component; we do not examine this case.
The identification then comes from these assumptions on the functional form, and the assumptions themselves cannot be tested from $(\hat\theta,y)$.
Below we examine the three routes to point identification in turn and measure the sample size required to separate $\alpha=0.8$ from $\alpha=1$ at one standard error,
as well as the robustness to assumption violations as large as those observed in our semi-synthetic setting (Table~\ref{tab:loopholes}).
We write $\hat\alpha$ for the estimate of $\alpha$ obtained through each route.

\begin{table*}[t]
\caption{Routes to point identification. The required sample size is for separating $\alpha=0.8$ from $\alpha=1$ at one standard error,
with the method of computation in parentheses (ML: estimate from the Fisher information; MC: Monte Carlo of the inversion estimator).
The right column is the bias of $\hat\alpha$ when assumption violations as large as those observed on the semi-synthetic ECOC columns are injected.
For (L1), the problem is the small signal rather than bias, so the right column is left blank.
The values for (L3) are for skewness 0.45, a setting favorable to identification (about 2.4--3.2 times the median absolute skewness of 0.14--0.19 on the semi-synthetic columns).}
\label{tab:loopholes}
\begin{center}
\small
\begin{tabular}{l>{\raggedright\arraybackslash}p{3.0cm}>{\raggedright\arraybackslash}p{4.6cm}>{\raggedright\arraybackslash}p{3.4cm}}
\toprule
Route & Constraint imposed & Required sample size (method) & Bias of $\hat\alpha$ under violation \\
\midrule
(L1) Curvature & Exact logistic link & 280{,}000--370{,}000 (ML) / 1{,}750{,}000 (binned) & --- \\
(L2) Location & $\delta=0$ & 31{,}000 ($\mu=0.1$)--1{,}300 ($\mu=0.5$) (MC) & 0.19 at $\delta=0.03$ ($\alpha\in\{0.8,1\}$) \\
(L3) Shape & Known family of $\theta^*$, (R2) & 11{,}000--13{,}000 (skewness 0.45) (ML) & 0.23--0.55 under family misspecification \\
\bottomrule
\end{tabular}
\end{center}
\end{table*}

\paragraph{(L1) Curvature: dropping the probit approximation.}
Our link is logistic, not linear, and
\citet{SchennachHu2013} showed that under a nonlinear link, errors-in-variables models are identified
without additional information (except for a very special four-parameter family).
What carries the identification is the amount by which the exact posterior mean $\E[\sig(\theta^*)\mid\hat\theta]$
departs from a logistic curve, that is, its curvature.
The problem is the size of this signal.
When we compute the exact curves for the four configurations of Table~\ref{tab:ident} by Gauss--Hermite quadrature,
the maximum difference from the curve with $\alpha=1$ is
$0.00169$, $0.00400$, and $0.00725$ for $\alpha=0.8,0.6,0.4$, respectively.
By contrast, the binomial sampling error of a calibration set of $N=5{,}000$ split into 20 bins is $0.0316$.
The noise of the very curve used to measure the signal is 4--19 times larger than the signal.
When binned calibration curves are compared under the lenient criterion of one standard error, the required sample size is
$1{,}750{,}000$ for $\alpha=0.8$,
$312{,}000$ for $\alpha=0.6$, and $94{,}900$ for $\alpha=0.4$,
and nine times as many for three standard errors. Even a maximum-likelihood estimate requires $280{,}000$--$370{,}000$ for $\alpha=0.8$ (see (L3)).
The required sample size grows more steeply the closer $\alpha$ is to one, which is precisely the subtle case one most wants to decide in practice.
Setting aside the difference in premises, the identifiability suggested by the result of \citet{SchennachHu2013} cannot be exploited with realistic sample sizes in our setting.

\paragraph{(L2) Location: imposing $\delta=0$.}
Assuming $\delta=0$ reduces the unknowns to four, which can be solved for exactly from the four observables when $\mu\neq0$.
With $c_1=\bar m/(\bar m+b/a)$,
$\tau^2=V(1-c_1)$ and $\alpha=\sqrt{c_1^2/a^2-\pi Vc_1(1-c_1)/8}$;
plugging in the estimates of the observables gives the location-based inversion $\hat\alpha_{\mathrm{loc}}$.
This route requires one to two orders of magnitude fewer samples than the curvature route. Under the exact model, the bias of $\hat\alpha_{\mathrm{loc}}$ is below 2\% for $|\mu|\le1$,
and when the spread of the inversion estimator is measured by Monte Carlo (200 replicates), the required sample size is $31{,}000$ at $\mu=0.1$ and $1{,}300$ at $\mu=0.5$.
It is, however, fragile. Although it is robust to heavy-tailed $\varepsilon$ ($t_6$) and heteroscedasticity (variance ratio 13 as defined in Table~\ref{tab:resid}),
a shift of $\delta=0.03$ biases $\hat\alpha_{\mathrm{loc}}$ by up to $0.19$ for $\alpha\in\{0.8,1\}$ (up to $0.27$ at $\alpha=0.4$;
at $\mu=0.25$, $\alpha=0.8$ is estimated as $0.99$),
and a skewed bimodal $\theta^*$ biases it by up to $0.58$ for $\alpha\in\{0.8,1\}$ (up to $0.73$ at smaller $\alpha$).
In the semi-synthetic setting of Section~\ref{sec:ident-exp}, $|\delta|$ is at least $0.03$ in 77\% of the cases for CIFAR-100 and 89\% for CIFAR-10.
Imposing $\delta=0$ amounts to assuming that the classifier has no additive calibration bias,
which runs against the very reason Platt scaling includes an intercept.

\paragraph{(L3) Shape: dropping the Gaussianity of $\theta^*$.}
By analogy with Remark~\ref{rem:eiv}, $\alpha$ becomes identifiable when $\theta^*$ is not normal.
However, writing $\kappa_r$ for the $r$th cumulant, we have $\kappa_r(\hat\theta)=\alpha^r\kappa_r(\theta^*)+\kappa_r(\varepsilon)$ for $r\ge2$, so
exploiting this information requires imposing that $\varepsilon$ is Gaussian (R2).
If $\theta^*$ is skew-normal and its family is known (the most favorable condition), the Fisher information gives a required sample size of $11{,}000$--$13{,}000$ at skewness 0.45 and $2{,}600$--$3{,}400$ at skewness 0.85.
With the same method and $\theta^*$ known to be Gaussian, the required size is $280{,}000$--$370{,}000$, and only the information of (L1) remains.
This figure is smaller than the binned value for (L1) ($1{,}750{,}000$) because it uses maximum likelihood rather than binning.
But at skewness 0.45, merely replacing the Gaussian $\varepsilon$ with a $t_8$ distribution biases $\hat\alpha$ by $0.17$,
and even with Gaussian $\varepsilon$, misspecifying the family of $\theta^*$ (true: two-component mixture; model: skew-normal) biases it by
$0.23$--$0.55$.
Moreover, $\theta^*$ on the semi-synthetic columns is hardly skewed
(median absolute skewness per column 0.14--0.19).

\paragraph{A unified view.}
The three routes combine into a single statement.
The information that point-identifies $\alpha$, and hence the distinction between $\tau^2$ and $\tau^2_{\mathrm{oracle}}$, from $(\hat\theta,y)$
comes only from constraints on the functional form of the distributions.
Under (R1)--(R3), what can be obtained is the identified set of Proposition~\ref{prop:bounds}.
Dropping (R1) or (R3), or imposing $\delta=0$, makes point identification formally possible, but the resulting identification is either weak or fragile.
Under (R1)--(R3) with $\delta$ free, $\alpha$ is not identified for any $\mu$, and each route opened by imposing one constraint
either requires unrealistically large samples to detect the signal it relies on (L1) or breaks down under assumption violations as large as those observed in our semi-synthetic setting (L2, L3).
Sharing $\alpha$ across ECOC columns does not change the situation as long as only per-column marginal quantities are used.
The per-column unknowns $(\mu_j,s_j^2,\tau_j^2,\delta_j)$ and observables $(\bar m_j,V_j,a_j,b_j)$ are both four in number,
so the unknowns always exceed the observables by one, namely the shared $\alpha$.
This count does not include the covariances between columns,
$\mathrm{Cov}(\hat\theta_j,\hat\theta_{j'})=\alpha^2\mathrm{Cov}(\theta^*_j,\theta^*_{j'})+\mathrm{Cov}(\varepsilon_j,\varepsilon_{j'})$ for $j\neq j'$.
Each such covariance is one observable but contains two unknowns, $\mathrm{Cov}(\theta^*_j,\theta^*_{j'})$ and $\mathrm{Cov}(\varepsilon_j,\varepsilon_{j'})$, so on its own it does not contribute to identification.
That each column's $\theta^*_j$ is a function of the same class posterior probabilities is known from the code matrix.
The code matrix, however, gives only the form of the function, not the values of the covariances $\mathrm{Cov}(\theta^*_j,\theta^*_{j'})$.
To separate $\alpha$ in the same way as identification from multiple indicators in factor analysis, one must impose, in addition to errors being uncorrelated across columns,
that the covariances of $\theta^*$ across columns can be represented by fewer factors than there are columns (low rank).
On CIFAR-100, the degrees of freedom of the class posterior probabilities (99) exceed the number of columns (31), so the low-rank condition is also an assumption that does not follow from the code matrix.
These two assumptions are untestable, just like the constraints behind the three routes above.
Since the errors of columns produced by the same network can be correlated through the shared representation, the assumption of uncorrelated errors is also likely to be fragile,
but evaluating its strength and robustness is left for future work.

Formal identifiability and the strength of identification are properties at different levels.
Identifiability concerns uniqueness with infinite data, whereas the strength of identification is a matter of degree: whether the parameters can be distinguished in finite samples.
Econometrics studies the latter under the name weak identification.
The formal non-identification established in Sections~\ref{subsec:enum} and \ref{subsec:construct}
depends on (R1)--(R3), and dropping (R1) or (R3) makes the model identifiable in the strict sense.
Even so, identification is not recovered under realistic sample sizes and realistic violations of the assumptions.

\section{Measuring Scale Mismatch}
\label{sec:mismatch}

The non-identification of Section~\ref{sec:ident} would remain a theoretical concern unless $\alpha\neq1$ actually occurs.
In this section, we use the fact that $\theta^*$ is known in the semi-synthetic setting to measure $\alpha$ directly for each column.
We show three things.
The scale coefficient $\alpha$ departs substantially from one depending on the representation mismatch, the dataset, and the progress of training.
When $\alpha<1$, the direction of the bias of the estimator follows the prediction of Proposition~\ref{prop:bounds}.
The estimator beats the flat-prior formula only when $\alpha\approx1$;
on the compression side ($\alpha<1$), a pre-specified hypothesis to this effect was supported with CNNs trained on raw images.

\subsection{Representation Mismatch}
\label{sec:ident-exp}

We first progressively increase the mismatch between the representations of the teacher and the student, under three conditions:
\texttt{matched}, where the teacher and the student read the same features;
\texttt{disjoint-pca}, where the teacher reads the first half of the same PCA basis and the student the second half, with no coordinates shared;
and \texttt{cross-backbone}, where the teacher reads MobileNetV2 \citep{sandler2018mobilenetv2} and the student ResNet-50 features.
We compared them on two datasets, CIFAR-100 and CIFAR-10, over a total of 25 independently trained model pairs
(5 seeds per condition; CIFAR-10 has only two conditions because a single backbone is available).
Twenty-two pairs had epochs satisfying (S1), with a total of 661 epoch-level observations
(329 for CIFAR-100 and 332 for CIFAR-10).
Since the epochs within the same model pair are not independent samples,
the aggregates and tests below take, for each model pair, the median over the epochs satisfying (S1)
and use the model pair as the independent unit.
Because the setting is semi-synthetic, $\theta^*$ is known, so $\alpha$ and $\delta$ of \eqref{eq:deficit} can also be measured directly for each column.

\begin{table*}[t]
\caption{Relative error of the estimator within the same $\tau^2_{\mathrm{oracle}}$ band ($(1,2]$, CIFAR-100).
Each value is obtained by taking, for each pair, the median over the epochs that satisfy (S1) and fall in the band ((S1) is checked with the temperature-only fit $T$), and then the median of these values over the pairs in the condition. Bold marks the smaller error in each row. $n$ is the number of model pairs with epochs in the band.}
\label{tab:mismatch}
\begin{center}
\begin{tabular}{lrrr}
\toprule
Condition & $n$ & Our estimator & Flat-prior formula \\
\midrule
\texttt{matched} & 5 & \textbf{0.097} & 1.445 \\
\texttt{cross-backbone} & 4 & 0.705 & \textbf{0.313} \\
\texttt{disjoint-pca} & 2 & 0.880 & \textbf{0.608} \\
\bottomrule
\end{tabular}
\end{center}
\end{table*}

\begin{figure*}[t]
\begin{center}
\includegraphics[width=\linewidth]{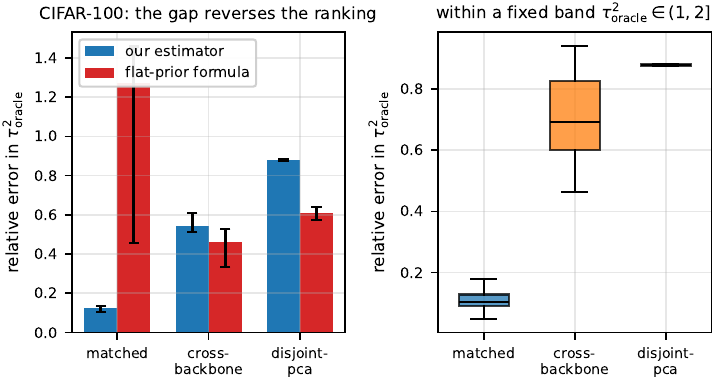}
\end{center}
\caption{Effect of representation mismatch on the estimator (CIFAR-100). In the left panel, each bar is the median over five pairs of each pair's median at the epochs satisfying (S1) (the same aggregation as in Section~\ref{sec:real}); the whiskers span the minimum to the maximum over the five pairs. Left: when the representations match, our estimator is far better than the flat-prior formula,
but when they differ the ranking reverses.
Right: the gap between matched and mismatched representations remains even within the same $\tau^2_{\mathrm{oracle}}$ band.
Note that $\tau^2_{\mathrm{oracle}}$ includes the scale-mismatch term, so fixing the band does not fully control for the noise level
(the box plots on the right are an epoch-level description to show the distribution and are not used for testing).}
\label{fig:mismatch}
\end{figure*}

With the same $\tau^2_{\mathrm{oracle}}$ band, dataset, and code,
the error is 7.2 times larger for \texttt{cross-backbone} and 9.0 times larger for \texttt{disjoint-pca} than for \texttt{matched} (6.7 and 8.5 for the medians over pooled epochs)
(Table~\ref{tab:mismatch}, Fig.~\ref{fig:mismatch}).
Regressing $\log(\text{relative error})$ on $\log\tau^2_{\mathrm{oracle}}$ at the model-pair level ($n=22$) gives
only $R^2=0.107$, but adding an indicator of representation mismatch raises it to $R^2=0.883$
(contribution $+0.776$; indicator coefficient $+1.212$, standard error $0.108$, $t=11.2$, $p<0.0001$;
the coefficient corresponds to a $3.36$-fold increase in error).
Moreover, $\hat\tau^2/\tau^2_{\mathrm{oracle}}$ (column medians at each epoch, per-pair medians over the epochs satisfying (S1), then medians over pairs)
is about one for CIFAR-100 \texttt{matched} ($1.04$; $0.95$--$1.04$ depending on the aggregation), $0.72$ for CIFAR-10 \texttt{matched},
and $0.45$ (CIFAR-100 \texttt{cross-backbone}), $0.43$ (CIFAR-10 \texttt{disjoint-pca}), and $0.12$ (CIFAR-100 \texttt{disjoint-pca}) for the conditions with mismatched representations.
For the three mismatched conditions, this agrees with the direction predicted by Proposition~\ref{prop:bounds} (underestimation when $\alpha<1$).
Indeed, for \texttt{cross-backbone} and \texttt{disjoint-pca} on CIFAR-100, $\alpha$ is $0.72$ and $0.66$,
and $(1-\alpha)^2s^2$ accounts for 22\% and 35\% of the logit-error variance.
The underestimation on CIFAR-10 under the \texttt{matched} condition, where $\alpha=1.66$ (Section~\ref{sec:matched-alpha}), is the $\alpha>1.5$ case discussed in Section~\ref{sec:signed},
where the condition of Proposition~\ref{prop:bounds} (iv) fails and a downward bias separate from $\alpha$ is also present.

\subsection{\texorpdfstring{$\alpha$}{alpha} under Matched Representations}
\label{sec:matched-alpha}

Section~\ref{sec:ident-exp} compared different degrees of representation mismatch.
Here we show that $\alpha$ does not equal one even when restricted to the matched condition (\texttt{matched}), first across datasets and then along training.

\paragraph{Comparison on CIFAR-10.}
When we repeat the construction of Section~\ref{sec:real} on CIFAR-10 (BCH(15,5)), even with matched representations
the relative error of the estimator is $0.282$ against $0.233$ for the flat-prior formula, and the advantage disappears (the estimator is better in 2 of 5 pairs).
The ratio $s^2/\tau^2_{\mathrm{oracle}}$ is about 0.8, within the range of (S2), so (S2) is not the cause.
Using the known $\theta^*$ to measure $\alpha$ of \eqref{eq:deficit} directly for each column gives
$1.09$ on CIFAR-100 and $1.66$ on CIFAR-10;
on CIFAR-10, 38\% of the logit-error variance comes from the scale mismatch $(1-\alpha)^2s^2$
(6\% on CIFAR-100).
That is, CIFAR-10 does not satisfy (S3) even when the teacher and the student read the same features.
This explanation is post hoc; Section~\ref{sec:cnn} tests it as a pre-specified prediction.

\paragraph{Change in $\alpha$ during training.}
In the runs of the \texttt{matched} condition of Section~\ref{sec:ident-exp} (5 seeds), $\alpha$ of \eqref{eq:deficit}
increases from $0.46$ (epoch 1) to $0.89$ (epoch 10) and $1.22$ (epoch 40) on CIFAR-100
and from $0.95$ to $1.25$ and $2.15$ on CIFAR-10, crossing one in both cases.
This is why the residual slope ($\alpha-1$) in Table~\ref{tab:resid} changes sign.
In this frozen-feature MLP setting, $\alpha<1$ early in training,
and $T_{\mathrm{eff}}<1$, so (S1) also fails (by Proposition~\ref{prop:bounds}, $\alpha<1$ is then established from the observables).
Later, $\alpha>1$, and (S3) fails while (S1) holds.
The estimator can return values close to the scored ground truth only in the intermediate period when $\alpha$ is close to one.
This trajectory is not reproduced with CNNs trained on raw images (Section~\ref{sec:cnn}).

\subsection{Pre-Specified Predictions Tested with Raw-Image CNNs}
\label{sec:cnn}

To test the above explanation on new data, we replaced the student with a ResNet-18 trained from scratch on raw images.
The hypotheses, decision criteria, and aggregation methods were fixed in written documents and code before the experiments were run.
There are three conditions: the teacher is the same frozen-feature MLP as above (\texttt{feat->cnn}),
the teacher is also a raw-image ResNet-18 (\texttt{cnn->cnn}),
and the same teacher is paired with a small two-layer convolutional student to deliberately produce $\alpha<1$ (\texttt{cnn->small}).
Training used SGD with cosine decay for 40 epochs with random cropping and horizontal flipping (Appendix~\ref{app:details});
of the 30 model pairs (2 datasets $\times$ 3 conditions $\times$ 5 seeds), 25 had epochs satisfying (S1)
(the five excluded pairs are \texttt{cnn->small} on CIFAR-100, whose $T_{\mathrm{eff}}$ stayed near one).
The teacher's test accuracy is $0.70$--$0.73$ on CIFAR-100 and $0.90$--$0.92$ on CIFAR-10,
and the validity condition of Section~\ref{sec:real} selected a teacher temperature of 2 on CIFAR-100 (1.5 for one pair) and 3--4 on CIFAR-10
(since the CNN teachers are overconfident, we widened the temperature grid to $\{1,1.5,2,3,4,6,8\}$).

The main hypothesis is ``the larger a model pair's scale-mismatch share $\rho_\alpha=(1-\alpha)^2s^2/\tau^2_{\mathrm{oracle}}$, the larger its estimation error''.
We specified before running that the test would be a one-sided Spearman correlation aggregated by the median over all epochs satisfying (S1),
with the aggregate at the first epoch satisfying (S1) reported alongside.
Aggregated by the median over all epochs satisfying (S1), the Spearman correlation between $\rho_\alpha$ and the relative error of the estimator is $+0.70$
($n=25$, one-sided $p<10^{-4}$), and $+0.89$ with the log error ratio against the flat-prior formula, so the hypothesis was supported.
Part of the first correlation ($+0.70$), however, follows from the definition: since $\tau^2_{\mathrm{oracle}}$ includes $(1-\alpha)^2s^2$,
even if the estimator returned the structural parameter $\tau^2$ exactly, its relative error with respect to $\tau^2_{\mathrm{oracle}}$ would equal $\rho_\alpha$.
In fact, the estimator also underestimates $\tau^2$ ($\hat\tau^2/\tau^2$ is $0.15$--$0.59$ in per-condition medians),
and the relative error with respect to $\tau^2$ still has a rank correlation of $+0.65$ with $\rho_\alpha$.
In the aggregate at the first epoch satisfying (S1), the correlation with the relative error is $+0.85$, whereas that with the log error ratio against the flat-prior formula is $-0.27$
(at this epoch, $\alpha$ is small in all pairs, $0.08$--$0.66$ per pair, and the range of $\rho_\alpha$ is narrow).
Ten pairs have epochs satisfying (S1) with $|\alpha-1|<0.15$ (all with ResNet-18 students on CIFAR-10),
and aggregating over those epochs alone, the estimator beats the flat-prior formula in 8 of the 10 pairs
(median relative error $0.29$ versus $0.84$).
This comparison is also a pre-specified hypothesis (supported if the estimator wins in at least 80\% of the qualifying pairs), and the result met the criterion.
Since this selection uses $\alpha$ measured from $\theta^*$, it is a test of the explanation, not a practical procedure.
At the stopping point a practitioner would choose (the epoch with the minimum validation loss of the student), $\alpha$ is $0.54$--$0.86$,
and the estimator is worse than the flat-prior formula in all five conditions satisfying (S1) (for example, $0.51$ versus $0.27$ for \texttt{cnn->cnn} on CIFAR-100).

More generally, raw-image CNN students often fail to reach $\alpha=1$.
On CIFAR-100, $\alpha$ is $0.56$--$0.73$ even after 40 epochs,
and the estimator is worse than the flat-prior formula in all 10 pairs (relative error $0.77$--$0.86$ versus $0.31$--$0.32$, per-condition medians).
In the frozen-feature experiments on CIFAR-10, $\alpha>1$ (stretching), whereas here $\alpha<1$ (compression) dominates,
so the directions are opposite. The pre-specified predictions were supported mainly on the compression side ($\alpha<1$),
which also supports the view that the $12.5\%$ median relative error of Section~\ref{sec:real} depends on the condition $\alpha\approx1$.
The stretching side ($\alpha>1$) is treated in the next subsection.

In the same experiment, we also predicted that the training trajectory seen with an MLP on frozen features ($T_{\mathrm{eff}}$ crossing one from below
and the logit error tracing a U shape) would recur, but it was not reproduced with raw-image CNNs (Appendix~\ref{app:epoch}).

\subsection{Direction of the Estimator's Bias}
\label{sec:signed}

Rather than tallying wins and losses, we check the prediction of Proposition~\ref{prop:bounds} itself.
The estimator returns the point of the identified set with $\alpha=1$. If the true $\alpha$ were known, $\tau^2_{\mathrm{oracle}}$ could be read off the same curve at the true $\alpha$
(ignoring the probit smoothing, the difference between the value the estimator returns and $\tau^2_{\mathrm{oracle}}$ is exactly $(1-\alpha)s^2$).
The following analysis was added after seeing the results.
Over all column-epoch observations where the estimator is defined and $\alpha\le T_{\mathrm{eff}}$, the rank correlation between the true $\tau^2_{\mathrm{oracle}}$ and
its reconstruction via \eqref{eq:idset} from the observables $(V,a)$ and the true $\alpha$ is $0.92$ for frozen features (18,375 observations) and $0.98$ for raw-image CNNs (22,548 observations),
with median ratios of $0.88$ and $0.99$
(95\% intervals of the rank correlations from the model-pair bootstrap: $[0.79,\,0.96]$ and $[0.96,\,0.98]$).
For the estimator, which returns the point $\alpha=1$ from the same observables, the rank correlations are only $0.58$ and $-0.45$.
The observables lack exactly $\alpha$; supplying it nearly reproduces the logit-error variance.
The sign of $\hat\tau^2-\tau^2_{\mathrm{oracle}}$ agrees with the sign of $\alpha-1$ (underestimation when $\alpha<1$) in 75\% of the observations for frozen features and 95\% for CNNs.

The results are asymmetric between the two directions (Table~\ref{tab:signed}).
The observations with $\alpha\le0.95$ (10,719 for frozen features and 20,883 for CNNs) are underestimated without a single exception (0 of the 55 model pairs contain an overestimate), as predicted.
On the $\alpha>1$ side, by contrast, the predicted tendency toward overestimation appears only for frozen features with $1.05<\alpha\le1.2$ (54\% of the observations overestimated),
and for $\alpha>1.5$ (the frozen-feature CIFAR-10 \texttt{matched} condition) the estimator returns to underestimation.
The underestimation for $\alpha>1.5$ does not contradict Proposition~\ref{prop:bounds} (iv), however.
In the observations of this band with $\alpha\le T_{\mathrm{eff}}$, the condition $\pi Va(1-a)/8\le1$ fails almost always (99.7\%),
and the direction of the bias computed on the identified-set curve from the observables and the true $\alpha$ is also underestimation in 68\% of the observations.
The mismatch with the prediction occurs in the band where $\alpha$ slightly exceeds one ($1.05<\alpha\le1.5$):
there the curve predicts overestimation for all but one observation, but only about half of the frozen-feature observations and 6\% of the CNN observations are actually overestimated.
Even at $\alpha\approx1$, the estimator underestimates (the median of $\hat\tau^2/\tau^2_{\mathrm{oracle}}$ is around 0.7), indicating a downward bias separate from $\alpha$.
Heavy tails and heteroscedasticity (Table~\ref{tab:resid}) and large additive shifts ($|\delta|=0.23$ for CIFAR-10 \texttt{matched}) are candidate causes of this downward bias, but we have not disentangled them.
By Proposition~\ref{prop:bounds}, scale mismatch on the stretching side ($1<\alpha\le T_{\mathrm{eff}}$) cannot be detected from the observables.

\begin{table*}[t]
\caption{Bias of the estimator by range of $\alpha$. Values are medians of $\hat\tau^2/\tau^2_{\mathrm{oracle}}$; parentheses give the share of overestimated observations.
Computed over all column-epoch observations where the estimator is defined; --- means that there are no observations in the range.}
\label{tab:signed}
\begin{center}
\small
\setlength{\tabcolsep}{4pt}
\begin{tabular}{lrrrrrrr}
\toprule
$\alpha$ & $\le0.5$ & $(0.5,0.8]$ & $(0.8,0.95]$ & $(0.95,1.05]$ & $(1.05,1.2]$ & $(1.2,1.5]$ & $>1.5$ \\
\midrule
Frozen features & 0.01 (0\%) & 0.21 (0\%) & 0.45 (0\%) & 0.68 (9\%) & 1.02 (54\%) & 0.92 (37\%) & 0.68 (0.4\%) \\
Raw-image CNN & 0.03 (0\%) & 0.23 (0\%) & 0.50 (0\%) & 0.76 (0\%) & 0.85 (2\%) & 0.92 (13\%) & --- \\
\bottomrule
\end{tabular}
\end{center}
\end{table*}

\subsection{Detecting Scale Mismatch from the Observables}
\label{sec:detect}

The only certain detection of scale mismatch from the observables is $T_{\mathrm{eff}}<1\Rightarrow\alpha<1$ (Proposition~\ref{prop:bounds}).
We tested four candidate cues, fixed before the experiment, that might carry further information about $\alpha$
(the ratio of the calibration error rate to the error rate implied by the model, the coefficient of variation of the temperature-only fit $T$ across columns, the Platt intercept, and the share of columns for which $\hat\tau$ is undefined)
(details in Appendix~\ref{app:detect}).
At the model-pair level, the Platt intercept had the largest explanatory power among the cues, at 45\% of the contribution of the representation-mismatch indicator ($+0.776$ in the regression of Section~\ref{sec:ident-exp}).
This does not, however, reflect the location information of (L2),
and since $\mu$ and $\delta$ are unknown, it does not yield a procedure that isolates $\alpha$ (Appendix~\ref{app:detect}).
The Platt intercept is a cue to scale mismatch, but not an established detection procedure.

\subsection{Implications}

\begin{remark}
\label{rem:scope}
The estimator of Corollary~\ref{cor:est} returns the point $\alpha=1$ of the identified set of Proposition~\ref{prop:bounds}.
$\alpha=1$ can be refuted from the observables ($T_{\mathrm{eff}}<1$) but not confirmed.
Confirming it requires information outside $(\hat\theta,y)$, such as arguing from how the model is constructed
or bounding $\alpha$ by comparison with a classifier with a larger representation.
\end{remark}

To summarize this section, the bounds of the identified set held in 99.9\% of the semi-synthetic observations,
and the bias of the estimator has the predicted direction on the $\alpha<1$ side.
The situations where the estimator beat the flat-prior formula (frozen-feature CIFAR-100 \texttt{matched}, and periods with $|\alpha-1|<0.15$ for raw-image CNNs) all have $\alpha\approx1$,
and those where it lost its advantage (representation mismatch, frozen-feature CIFAR-10, raw-image CNNs on CIFAR-100, and the practitioner's stopping point)
all have $\alpha$ away from one.
The fitted temperature confounds three things (noise, prior shrinkage, and scale mismatch),
and \eqref{eq:V} separates noise from prior shrinkage only when $\alpha=1$.
If $\alpha$ is unknown, none of the three is point identified.

\section{Related Work}
\label{sec:related}

\paragraph{Temperature scaling and calibration.}
\citet{pmlr-v70-guo17a} showed that temperature scaling is a simple and effective correction for modern classifiers, and it has since become the standard choice.
They also report that calibration deteriorates while discriminative performance keeps improving.
In the setting of an MLP on frozen features, the standard deviation of the logit error, $\tau_{\mathrm{oracle}}$ (which includes the scale-mismatch term), follows a U-shaped trajectory over training, consistent with this phenomenon (Appendix~\ref{app:epoch}).
Through a large-scale comparison, \citet{minderer2021revisiting} report
that the length of pretraining moves models along the Pareto set of accuracy and calibration
(models trained longer are more accurate and less calibrated).
Section~\ref{sec:matched-alpha} of this paper measures how $\alpha$ moves over training epochs and thereby changes the assumption on which the estimator rests.
\citet{mattei2026well} characterize temperature scaling as an information projection that maximizes entropy
and show that it is the unique linear scaler that preserves the ranking of predictions.
Their analysis takes a different perspective (entropy geometry) and does not address the conflation of noise and prior shrinkage or the limits of identification.
\citet{berta2026structured} motivate parametric recalibration maps based on logistic regression from a simple generative-model setting
and discuss maps more expressive than temperature scaling.
Whereas they derive the form of the map, we take a Platt-type map as given and ask what its parameters measure.
Under Gaussian inputs and a probit teacher (equivalent to labels obtained by adding Gaussian noise to the teacher's score and taking the sign),
the calibration curve of the confidence of logistic regression and the uncertainty of the Bayes-optimal predictor have been obtained in closed form in the high-dimensional limit \citep{clarte2023theoretical}.
That noise is on the label-generating side and differs from the classifier error $\varepsilon$ of this paper,
but the work is close to ours in that it analyzes the distortion of a learned classifier's confidence analytically.
\citet{kristiadi2020being} show that the overconfidence of ReLU networks on inputs far from the training data
is mitigated by making only the last layer approximately Bayesian; this concerns the model itself rather than the interpretation of a fitted temperature.

Other mechanisms that bias a fitted temperature when it is read as a measure of the true uncertainty have also been reported.
\citet{tao2026ambiguous} show, under simplifying assumptions, that a temperature fitted on majority-voted labels is biased toward underestimating annotator uncertainty,
and \citet{wu2026transts} propose a correction to temperature scaling under label noise.
Both deal with uncertainty on the label side, whereas we deal with errors on the logit side.
We show that the temperature confounds noise, prior shrinkage, and scale mismatch,
that under scale mismatch these are only partially identified (Proposition~\ref{prop:bounds}), and in which direction the estimator is then biased.
The relation to Platt scaling \citep{Platt1999} was discussed in Remark~\ref{rem:platt}.
The probit approximation goes back to \citet{MacKay1992Classification}.
For calibration measures and extensions to the multi-class case,
see \citet{kull2019dirichlet}, \citet{widmann2019kce}, and \citet{gupta2022toplabel}.
Our analysis is per binary column, and its relation to the multi-class temperature was discussed at the end of Section~\ref{sec:setup}.

The work closest to ours is our previous Bayesian formulation of calibration under the logit-noise model~\citep{abe2026logitnoise}.
It derives the Bayes-optimal calibration function under a Gaussian prior and its probit approximation (of Platt type),
but discusses the correspondence between temperature and noise only in the flat-prior limit.
Building on that framework, we address the interpretation of the fitted temperature for $s^2<\infty$,
the observability of $\tau$, and the limits of identification.

\paragraph{Identification in measurement-error models.}
The content of Section~\ref{sec:ident} belongs more to the classical identification theory of errors-in-variables (measurement-error) models
than to the calibration literature.
The identification conditions for linear measurement-error models were given by \citet{Reiersol1950}, and their extension to nonlinear models by \citet{SchennachHu2013}.
Since their premises (continuous outcomes, independence of the outcome error, and, for the latter, an unknown regression function) do not match our setting,
we cite them only as analogous settings (Remark~\ref{rem:eiv}, Section~\ref{subsec:exact}).
Our identified set (Proposition~\ref{prop:bounds}) corresponds to the reverse-regression side of the Gini--Frisch bounds, which are often regarded as the oldest example of partial identification
\citep{gini1921,frisch1934,tamer2010partial};
the multivariate generalization is due to \citet{klepper1984consistent}.
Our contribution is not to improve on these theorems,
but to point out that the assumptions routinely made in calibration practice (additive Gaussian noise in logit space
and a Gaussian prior) have a structure analogous to this classical non-identification,
and to measure, in realistic settings, how much identifying information the nonlinearity actually provides.
In the measurement-error literature, additional information (instrumental variables, repeated measurements, validation data)
is the standard means of restoring identification \citep{carroll2006measurement},
and the ``comparison with a classifier with a larger representation'' mentioned in Remark~\ref{rem:scope}
is additional information in this sense.
Reading the Platt slope as a degree of shrinkage is also an old idea in the calibration literature,
going back to the calibration slope and intercept of predictions by logistic regression \citep{cox1958two}
and to the calibration slope as an indicator of overfitting of prediction models \citep{vanhouwelingen1990predictive,steyerberg2019clinical}.
Corollary~\ref{cor:est} combines this slope with $\Var(\hat\theta)$ to separate noise from the width of the prior,
and in this respect it has the same structure as the reliability ratio (attenuation factor) of measurement-error theory \citep{carroll2006measurement}.
Calibration is also not the only setting in which the same effect can be attributed either to noise or to an insufficient representation, leaving the two indistinguishable.
\citet{yacoby2022mitigating} show that in Bayesian neural networks with latent variables,
explanatory power shifts between the weights and the latent noise variables, so that
multiple distinct parameter settings exist that explain the data equally well (non-identifiability).
Our results show that an analogous non-identifiability arises in the interpretation of a single, widely used parameter,
the calibration temperature.

\section{Limitations}
\label{sec:limits}

Our claims have the following limitations.

\begin{enumerate}
\item The ground truth $p^*$ is constructed rather than observed. The verification on real images in Sections~\ref{sec:real} and \ref{sec:mismatch}
  is semi-synthetic, based on teacher relabeling; only the features and networks are real.
  Since the true $\theta^*$ is not available for real data, this constraint is fundamental and cannot be avoided.
\item The estimator cannot be applied when $T_{\mathrm{eff}}\le1$ (S1). For $T_{\mathrm{eff}}<1$, scale compression ($\alpha<1$) is established,
  but only a lower bound on the logit-error variance is obtained. An MLP on frozen features entered this region early in training; for raw-image ResNet-18 students, the column median stayed above one in 98\% of the pair-epochs after epoch 1 (Appendix~\ref{app:epoch}), although individual columns entered it.
\item A matching logit scale ($\alpha=1$) cannot be confirmed from the classifier output (Proposition~\ref{prop:bounds}).
  This is a limitation and, at the same time, one of the results of this paper.
  The proposition holds under (R1)--(R3), and on the semi-synthetic columns the upper bound was violated in 0.1\% of the observations.
\item In the band where $\alpha$ slightly exceeds one ($1.05<\alpha\le1.5$), the sign of the estimator's bias often does not match the prediction of the affine Gaussian model: only about half of the frozen-feature observations and 6\% of the CNN observations are overestimated (Section~\ref{sec:signed}).
  We have not determined the cause of the downward bias that remains even at $\alpha\approx1$.
\item The positive result on real image features is conditional. The aggregation over evaluation epochs was changed after seeing the results,
  and under the rule fixed before the experiment the estimator was worse than the flat-prior formula (Section~\ref{sec:real}).
  Moreover, its advantage is limited to situations with $\alpha\approx1$ (Section~\ref{sec:mismatch}).
\item Generality. We used only two datasets (CIFAR-100 and CIFAR-10), MLPs on frozen features and raw-image CNNs (ResNet-18 and a small CNN),
  and BCH codes. The analysis is per binary column; we do not develop a theory of the multi-class temperature (we only report measurements in Appendix~\ref{app:epoch}).
  We have not separated differences in training method (Adam with a constant learning rate versus SGD with cosine decay) from differences in input (frozen features versus raw images).
  For raw-image CNNs, the resampled labels are reused for augmented images, which assumes that $p^*$ is invariant to augmentation
  (the assumption is least plausible for \texttt{feat->cnn}, where the teacher reads features computed without augmentation).
  The value of $\alpha$ depends on the choice of teacher temperature. In the frozen-feature \texttt{matched} condition, when we dropped the validity condition and instead fixed the teacher temperature
  at $\{1.5,2,3,4\}$ (5 pairs each; a post hoc check), the median of $\alpha$ over the five pairs ranged over $0.93$--$1.09$ on CIFAR-100
  and $1.59$--$1.92$ on CIFAR-10 (per-pair values $0.88$--$1.12$ and $1.52$--$1.99$; the values $1.09$ and $1.66$ in Section~\ref{sec:matched-alpha} are at the temperatures selected by the validity condition).
  The contrast of $\alpha\approx1$ on CIFAR-100 and $\alpha>1.5$ on CIFAR-10, however, held at every teacher temperature.
  We have not checked this in the raw-image CNN experiments.
\item The affine form of \eqref{eq:deficit}.
  We represent scale mismatch by a single coefficient $\alpha$, whereas it may in fact be nonlinear.
  Since $\alpha$ is always defined as a least-squares coefficient, the decomposition \eqref{eq:oracle} holds,
  but $\varepsilon$ is only uncorrelated with $\theta^*$ and not necessarily independent of it.
  Still, the fact that the values computed via \eqref{eq:idset} from the observables and the true $\alpha$ agree with the ground truth with rank correlations of $0.92$--$0.98$
  suggests that the affine approximation is valid as a coarse description.
\item We have not examined whether the covariances between ECOC columns can be used to identify $\alpha$ (Section~\ref{subsec:exact}).
\end{enumerate}

\section{Conclusion}
\label{sec:conclusion}

The temperature fitted by validation NLL measures not the noise level
but the product of noise and prior shrinkage (Proposition~\ref{prop:teff}).
If the scale of the classifier logit matches that of the true logit ($\alpha=1$), the two can be separated because $\Var(\hat\theta)$ is observable,
and the logit-error variance can be estimated without knowing $\theta^*$ (Corollary~\ref{cor:est}).

This premise, however, cannot be checked from the observables.
Allowing mismatches in scale and location gives five unknowns and four observables, and the logit-error variance is not point identified.
Under Gaussianity and the probit approximation, all that the observables imply is $\alpha\le T_{\mathrm{eff}}$ and a lower bound on the logit-error variance;
the bound $\alpha\le T_{\mathrm{eff}}$ is the classical reverse-regression bound, which here takes the form of the fitted temperature itself (Proposition~\ref{prop:bounds}).
Hence $\alpha=1$ can be refuted but not confirmed.
The information needed for point identification comes only from untestable constraints on the functional form of the distributions,
and the routes it opens either require unrealistically large samples to detect the signal they rely on or break down under assumption violations as large as those observed in our semi-synthetic setting (Section~\ref{sec:ident}).

In our semi-synthetic setting, this mismatch did occur and dominated the estimation error.
The bounds of the identified set held in 99.9\% of the 52,200 column-epoch observations, and the bias of the estimator had the predicted direction (underestimation) without exception for $\alpha\le0.95$.
The estimator beat the flat-prior formula only in situations with $\alpha\approx1$
(median relative error $12.5\%$ on frozen-feature CIFAR-100; this aggregate was chosen after seeing the results, and under the rule fixed before the experiment the flat-prior formula won),
and this pattern, an advantage only near $\alpha\approx1$, was supported on the compression side ($\alpha<1$) by a pre-specified test with raw-image CNNs (Section~\ref{sec:mismatch}).
The pre-specified main hypothesis of the raw-image CNN experiments (the larger the scale-mismatch share, the larger the error) gave a rank correlation of $+0.70$ under the pre-specified metric, and $+0.65$ under the $\tau^2$-based metric that removes the component that follows mechanically from the definition.
The stretching side ($\alpha>1$) cannot be detected from the observables, and in the band where $\alpha$ slightly exceeds one the model cannot predict the sign of the bias either.
The fitted temperature confounds not two things but three,
and if $\alpha$ is unknown, none of the three is point identified.

The implications for calibration practice are limited.
The calibration map itself is not new (Remark~\ref{rem:platt}),
and what this paper provides is not improved calibration performance
but an interpretation of what the fitted temperature, a widely used quantity, measures,
and a delineation of the conditions under which that interpretation is valid.

In particular, our results do not support reading a fitted temperature as the noise level of a classifier
and using it as an indicator of predictive uncertainty in high-stakes decisions, for example in medicine.

\appendices

\section{Measurements along the Epoch Axis}
\label{app:epoch}

Using CIFAR-100 and real DNNs, we measured the temperature and the noise at each epoch of training.
The measurements in this appendix are for the frozen-feature MLP setting. There are two settings: a semi-synthetic setting where $\theta^*$ is known (a separate run with the same construction as Section~\ref{sec:real};
teacher relabeling, 40 epochs, 3 seeds), and
a setting where ECOC outputs of BCH(31,11) are trained on real labels (60 epochs, 3 seeds; a multi-class softmax output is also trained on the same features as a control).
The former allows $\tau_{\mathrm{oracle}}$ to be scored but includes a constructed component; the latter uses real labels but has no $\theta^*$.

\begin{figure*}[t]
\begin{center}
\includegraphics[width=\linewidth]{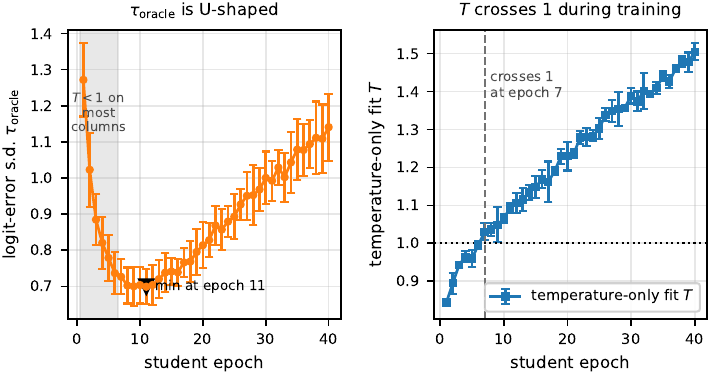}
\end{center}
\caption{The training-time axis (semi-synthetic setting; error bars over 3 seeds).
Left: the standard deviation of the logit error, $\tau_{\mathrm{oracle}}$, traces a U shape with its minimum at epoch 11.
The shaded band at the left is the region where the temperature-only fit $T$ is below one on a majority of the columns (the estimator, which uses $T_{\mathrm{eff}}$, is undefined on a majority of the columns in the same epochs);
the steep early part of the descending branch of $\tau_{\mathrm{oracle}}$ (up to roughly epoch~7) lies in this region.
Right: the column median of the temperature-only fit $T$ crosses one at epoch 7.}
\label{fig:epoch}
\end{figure*}

\paragraph{Trajectory of the fitted temperature.}
In the semi-synthetic setting, the column median of the temperature-only fit $T$ crosses one at epoch 7 (Fig.~\ref{fig:epoch}, right),
and in the real-label setting the median of the per-column fitted temperatures $T_{\mathrm{eff}}$ crosses one at epochs 11, 13, and 11 in the three seeds; the crossing reproduces across seeds in both settings.
Fitting a single multi-class temperature to the softmax output of the same runs gives $0.91$ at epoch 1 and a value above one at epoch 3 (in all 3 seeds).
The time of the crossing depends on the setting and on the kind of temperature, but the crossing itself is common.
Before the per-column fitted temperatures cross, $T_{\mathrm{eff}}<1$, which is outside the scope of our generative model (S1).

\paragraph{Trajectory of the logit error.}
Measuring $\tau_{\mathrm{oracle}}$, which includes the scale-mismatch term of~\eqref{eq:oracle}, in the semi-synthetic setting
gives a U shape, $1.272$ (epoch 1) $\to0.699$ (epoch 11, minimum) $\to1.141$ (epoch 40)
(Fig.~\ref{fig:epoch}, left), moving by a factor of up to 1.8.
The observable estimator appears to rise monotonically: it is undefined on most columns while $T_{\mathrm{eff}}\le1$ (roughly the first 7 epochs),
and over the remaining descending epochs (roughly 7--11) it is defined but misses the further decrease of $\tau_{\mathrm{oracle}}$
because $\alpha<1$ there and the estimator returns the $\alpha=1$ point (Proposition~\ref{prop:bounds} (iv)).
The range of epochs in which the estimator is undefined is a direct consequence of the scope of applicability (S1) required by Corollary~\ref{cor:est}.
This measurement suggests that whether $T_{\mathrm{eff}}$ is above or below one may depend not only on the data and architecture
but also on when training is stopped.
It is also consistent with the phenomenon reported by \citet{pmlr-v70-guo17a}, in which discriminative performance keeps improving while calibration deteriorates.

\paragraph{Reproduction with raw-image CNNs.}
In the raw-image CNN experiments of Section~\ref{sec:cnn}, we predicted before running the experiments that, in each condition, at least 4 of 5 pairs would show
``$T_{\mathrm{eff}}$ and $\alpha$ both crossing one from below, with the minimum of $\tau^2_{\mathrm{oracle}}$ at an interior epoch,''
but no condition satisfied it (the maximum was 2 of 5 pairs for CIFAR-10 \texttt{feat->cnn}).
For ResNet-18 students, the column-median $T_{\mathrm{eff}}$ is already above one at epoch 1 ($1.09$--$1.20$; $0.97$--$1.01$ for \texttt{cnn->small}). It stays above one in 98\% of the later pair-epochs (16 of the 780 pair-epochs after epoch 1 dip below one, at epochs 2--12), so these students have no sustained period in which most columns are underconfident.
$\alpha$ crosses one only on CIFAR-10 ($0.27\to0.87\to1.20$ for \texttt{cnn->cnn} at epochs 1, 20, and 40),
and for ResNet-18 students it stays at $0.56$--$0.73$ after 40 epochs on CIFAR-100 ($0.15$ for \texttt{cnn->small}).
For ResNet-18 students, the minimum of $\tau^2_{\mathrm{oracle}}$ is at interior epochs 17--25 on CIFAR-10 and at the end (epochs 32--40) on CIFAR-100;
for \texttt{cnn->small} it is at the end on both datasets.
The statements in this appendix that ``the temperature crosses one'' and ``$\tau_{\mathrm{oracle}}$ traces a U shape'' are therefore limited to the frozen-feature MLP setting.
We have not separated differences in training method (SGD with cosine decay versus Adam with a constant learning rate) from differences in input (raw images versus frozen features).

The non-monotonicity seen with an MLP on frozen features is not unique to our setting. \citet{berta2025refine}
independently showed with a variational formulation that calibration error and discrimination error are not minimized simultaneously during training,
and a similar confidence--calibration paradox has been reported in the training of language models
\citep{phases2025uncertain}.
Both report, with different measures, that the quality of calibration does not move monotonically during training;
our measurement in this appendix, limited to the frozen-feature MLP setting, suggests that this non-monotonicity is consistent with the U-shaped trajectory of a single quantity, the standard deviation of the logit error. Note, however, that this quantity includes the scale-mismatch term, so part of the U shape reflects changes in $\alpha$.

\section{Details of Detecting Scale Mismatch}
\label{app:detect}

We also tested whether scale mismatch can be detected from observable quantities.
We took four candidates: the ratio of the calibration error rate to the error rate implied by the model, the coefficient of variation of the temperature-only fit $T$ across columns, the Platt intercept,
and the share of columns for which $\hat\tau$ is undefined.
Before the experiment, we specified the criteria (D1) whether a candidate separates the conditions, (D2) whether it separates them even within the same $\tau^2_{\mathrm{oracle}}$ band,
and (D3) whether it predicts the error of the estimator beyond the noise level.
At the epoch level ($n=661$), all four candidates stayed at or below 30\% of the contribution of the representation-mismatch indicator.
When the same test is performed at the model-pair level ($n=22$), however,
the error-rate ratio, the coefficient of variation of $T$, and the undefined share stay low relative to the contribution of the representation-mismatch indicator ($+0.776$)
(24\%, 22\%, and 0\%, respectively),
whereas the Platt intercept reaches 45\%.
Controlling for the dataset, it is about 50\%.

This explanatory power does not come from the location information of (L2).
Computing the location-based inversion $\hat\alpha_{\mathrm{loc}}$ for each model pair,
its rank correlation with the true $\alpha$ is only $0.46$ ($p=0.03$),
and for the CIFAR-10 \texttt{matched} condition it returns $0.99$ against a true value of $1.66$.
On the other hand, the magnitude of the intercept $|b|$ explains 63\% of the variance of $\alpha$ across model pairs (73\% with a dataset term).
Under \eqref{eq:deficit}, the Platt intercept is $\{\mu(1-\alpha\beta)-\beta\delta\}/\sqrt{1+\pi v^2/8}$,
which also depends on $\alpha$, so part of the association can arise from the structure.
Since $\mu$ and $\delta$ are unknown, however, this does not yield a procedure that isolates $\alpha$ from the intercept.
The strong association in the semi-synthetic setting also reflects that $\alpha$ and $\delta$ move together
(for example, $\alpha=1.66$ and $|\delta|=0.23$ in the CIFAR-10 \texttt{matched} condition).
In the raw-image CNN experiments (Section~\ref{sec:cnn}), the intercept magnitude $|b|$ still explains 57\% of the variance of $\alpha$, so the association is not specific to this pipeline.
The Platt intercept is a cue to scale mismatch, but not an established detection procedure.

\section{Experimental Details}
\label{app:details}

\paragraph{Splits.}
From the 50{,}000 training images we hold out a validation set of 5{,}000 (used to select the teacher's checkpoint and, in Section~\ref{sec:cnn}, the student's stopping point) and a calibration set of 5{,}000;
the remaining 40{,}000 are used for training, and the 10{,}000 test images only for the teacher's test accuracy.
The same split is used in the raw-image experiments.
All per-column quantities ($V$, $a$, $b$, $T$, and $\tau^2_{\mathrm{oracle}}$) are computed on the calibration set.

\paragraph{Frozen-feature MLPs.}
Teacher and student are MLPs with two hidden layers (1{,}024 and 512 units, ReLU, dropout 0.3),
trained with Adam (constant learning rate $10^{-3}$, weight decay $10^{-4}$, batch size 512) for 40 epochs.
The teacher is trained with the cross-entropy on the real labels, and its checkpoint with the smallest validation NLL is kept.
Labels are then drawn once from $p^*$ and kept fixed;
the student has one output logit per code column and is trained with the binary cross-entropy on the code bits of these labels.

\paragraph{Raw-image CNNs.}
Teachers and students are trained with SGD (Nesterov momentum 0.9, learning rate 0.1 with cosine decay, weight decay $5\times10^{-4}$, batch size 256) for 40 epochs,
with random cropping (4-pixel padding) and horizontal flipping.

\section*{Acknowledgment}
The authors used Claude (Anthropic), a generative AI system, as follows.
Text: it assisted in translating the authors' Japanese draft into English and in editing the text of all sections.
Proofs: it assisted in writing the Lean~4 formalization in the public repository (Section~\ref{subsec:bounds}); the propositions and their proofs in the paper are the authors' own, and every formal proof is checked by the Lean kernel.
Code: it assisted in writing the scripts that produce the figures and the experiments of Sections~\ref{sec:synth}--\ref{sec:mismatch} and Appendices~\ref{app:epoch}--\ref{app:details}.
It was also used to survey related work (Section~\ref{sec:related}) and to check the consistency of the text, tables, and proofs.
The authors checked all content and take full responsibility for it.

\bibliographystyle{IEEEtranN}
\bibliography{ref}

\EOD

\end{document}